%% file: main.tex
\documentclass[10pt,twocolumn,letterpaper]{article}

\usepackage{cvpr} 

\input{preamble}
\usepackage{needspace}
\newcommand{\spoton}{\textit{SpotOn}}
\input{tables/stroke_unified_data}

\definecolor{cvprblue}{rgb}{0.21,0.49,0.74}
\usepackage[breaklinks,colorlinks,allcolors=cvprblue]{hyperref}

\def\confName{CVPR}
\def\confYear{2027}

\title{\spoton{}: From Visual Perception to Precise Physical Contact\\
with a Mobile Billiards Robot\\[3pt]
{\large --- Robotics Is a Contact Game}}

\author{%
Zi Wang$^{1}$ \quad Bike Zhang$^{1}$ \quad Haoru Xue$^{1}$ \quad
Wenli Xiao$^{2}$ \quad Yen-Jen Wang$^{1}$ \quad Shankar Sastry$^{1}$\\[3pt]
$^{1}$University of California, Berkeley \qquad
$^{2}$Carnegie Mellon University
}
\hypersetup{%
  pdftitle={SpotOn: From Visual Perception to Precise Physical Contact with a Mobile Billiards Robot --- Robotics Is a Contact Game},
  pdfauthor={Zi Wang, Bike Zhang, Haoru Xue, Wenli Xiao, Yen-Jen Wang, Shankar Sastry},
  pdfsubject={Precise aiming and learned stroke correction for a mobile billiards robot}
}

\begin{document}
\flushbottom
\maketitle
\suppressfloats[t]
\input{sec/abstract}
\input{fig/teaser}
\input{sec/introduction}
\input{sec/method}
\renewcommand{\textfraction}{0.18}
\setlength{\textfloatsep}{2pt plus 1pt minus 1pt}
\setlength{\dbltextfloatsep}{2pt plus 1pt minus 1pt}
\setlength{\floatsep}{2pt plus 1pt minus 1pt}
\setlength{\dblfloatsep}{3pt plus 1pt minus 1pt}
\newcounter{savedexperimenttopnumber}
\setcounter{savedexperimenttopnumber}{\value{topnumber}}
\setcounter{topnumber}{1}
\AddToHook{shipout/after}[restore-experiment-floats]{%
  \ifnum\value{page}=\getpagerefnumber{tab:study-r1}\relax
    \setcounter{topnumber}{\value{savedexperimenttopnumber}}%
    \RemoveFromHook{shipout/after}[restore-experiment-floats]%
  \fi
}
\input{sec/evaluation_all}
\input{sec/related_work}
\input{sec/conclusion}

\FloatBarrier
\input{sec/acknowledgments}
{\small
    \bibliographystyle{ieeenat_fullname}
    \bibliography{main}
}

\clearpage
\appendix
\raggedbottom
\setlength{\intextsep}{3pt plus 1pt minus 1pt}
\renewcommand{\textfraction}{0.05}
\noindent The appendix gives implementation and training details
(Section~\ref{sec:appendix-implementation}), physical measurements
(\ref{sec:appendix-perception-evidence}), simulation and stroke studies
(\ref{sec:appendix-simulation}, \ref{sec:appendix-stroke-studies}), and agent protocols
(\ref{sec:appendix-agent}). Table~\ref{tab:prior-platforms} compares prior systems.
\input{sec/appendix_implementation_20261114}

\input{sec/appendix_perception_evidence_20261115}
\input{sec/appendix_simulation_20261114}
\section{Stroke evaluation}
\label{sec:appendix-stroke-studies}
\input{sec/appendix_prior_platforms_20261116}

\input{sec/appendix_stroke_protocol_20261120}
\input{sec/appendix_stroke_evidence_20261115}
\input{sec/appendix_agent_20261114}

\end{document}

%% file: preamble.tex
\usepackage{microtype}
\newcommand{\acknowledgments}[1]{\section*{Acknowledgments}#1\par}

\usepackage{placeins}
\usepackage{wrapfig}
\usepackage{tabularx}
\usepackage{colortbl}
\graphicspath{{figures/}}
\makeatletter
\renewcommand\paragraph{\@startsection{paragraph}{4}{\z@}%
  {6pt plus 1pt minus 1pt}{-1em}{\normalfont\normalsize\bfseries}}
\makeatother
\renewcommand{\textfraction}{0.05}
\makeatletter
\let\ftype@table\ftype@figure
\makeatother

%% file: tables/stroke_unified_data.tex
\newcommand{\StrokeValue}[2]{\csname stroke@#1@#2\endcsname}
\newcommand{\StrokeAttempts}{882}
\newcommand{\StrokeAcceptedTasks}{98}
\newcommand{\StrokeRefusedTasks}{2}
\expandafter\def\csname stroke@d600@launch\endcsname{0.385}
\expandafter\def\csname stroke@d600@lateral\endcsname{4.14}
\expandafter\def\csname stroke@dagger_r3@launch\endcsname{0.247}
\expandafter\def\csname stroke@dagger_r3@lateral\endcsname{2.49}
\expandafter\def\csname stroke@dagger_r3@vertical\endcsname{6.8}
\expandafter\def\csname stroke@dagger_r3@speed\endcsname{94}
\expandafter\def\csname stroke@dagger_r3@contacts\endcsname{825}
\expandafter\def\csname stroke@feedback_0.03@launch\endcsname{0.596}
\expandafter\def\csname stroke@feedback_0.03@lateral\endcsname{5.77}
\expandafter\def\csname stroke@feedback_0.03@vertical\endcsname{14.7}
\expandafter\def\csname stroke@feedback_0.03@speed\endcsname{34}
\expandafter\def\csname stroke@feedback_0.03@healthy\endcsname{32}
\expandafter\def\csname stroke@feedback_0.03@contacts\endcsname{828}
\expandafter\def\csname stroke@feedback_0.06@launch\endcsname{0.493}
\expandafter\def\csname stroke@feedback_0.06@lateral\endcsname{4.75}
\expandafter\def\csname stroke@feedback_0.06@vertical\endcsname{15.3}
\expandafter\def\csname stroke@feedback_0.06@speed\endcsname{33}
\expandafter\def\csname stroke@feedback_0.06@healthy\endcsname{31}
\expandafter\def\csname stroke@feedback_0.06@contacts\endcsname{828}
\expandafter\def\csname stroke@feedback_0.1@launch\endcsname{0.390}
\expandafter\def\csname stroke@feedback_0.1@lateral\endcsname{3.85}
\expandafter\def\csname stroke@feedback_0.1@vertical\endcsname{15.7}
\expandafter\def\csname stroke@feedback_0.1@speed\endcsname{33}
\expandafter\def\csname stroke@feedback_0.1@healthy\endcsname{31}
\expandafter\def\csname stroke@feedback_0.1@contacts\endcsname{828}
\expandafter\def\csname stroke@feedback_0.2@launch\endcsname{0.853}
\expandafter\def\csname stroke@feedback_0.2@lateral\endcsname{8.85}
\expandafter\def\csname stroke@feedback_0.2@vertical\endcsname{12.9}
\expandafter\def\csname stroke@feedback_0.2@speed\endcsname{33}
\expandafter\def\csname stroke@feedback_0.2@healthy\endcsname{31}
\expandafter\def\csname stroke@feedback_0.2@contacts\endcsname{828}
\expandafter\def\csname stroke@ppo160@launch\endcsname{0.317}
\expandafter\def\csname stroke@ppo160@lateral\endcsname{3.11}
\expandafter\def\csname stroke@ppo160@vertical\endcsname{13.0}
\expandafter\def\csname stroke@ppo160@speed\endcsname{72}
\expandafter\def\csname stroke@ppo52@launch\endcsname{0.439}
\expandafter\def\csname stroke@ppo52@lateral\endcsname{3.62}
\expandafter\def\csname stroke@ppo52@vertical\endcsname{12.1}
\expandafter\def\csname stroke@ppo52@speed\endcsname{61}
\expandafter\def\csname stroke@reference@launch\endcsname{0.789}
\expandafter\def\csname stroke@reference@lateral\endcsname{7.66}
\expandafter\def\csname stroke@reference@vertical\endcsname{14.5}
\expandafter\def\csname stroke@reference@speed\endcsname{34}
\expandafter\def\csname stroke@reference@ratio\endcsname{0.932}
\expandafter\def\csname stroke@reference@healthy\endcsname{32}
\expandafter\def\csname stroke@reference@contacts\endcsname{828}
\expandafter\def\csname stroke@scratch@launch\endcsname{0.232}
\expandafter\def\csname stroke@scratch@lateral\endcsname{2.17}
\expandafter\def\csname stroke@scratch@vertical\endcsname{7.4}
\expandafter\def\csname stroke@scratch@speed\endcsname{95}
\expandafter\def\csname stroke@scratch@ratio\endcsname{0.998}
\expandafter\def\csname stroke@scratch@healthy\endcsname{89}
\expandafter\def\csname stroke@scratch@contacts\endcsname{828}
\expandafter\def\csname stroke@teacher_deploy@launch\endcsname{0.191}
\expandafter\def\csname stroke@teacher_deploy@lateral\endcsname{1.87}
\expandafter\def\csname stroke@teacher_deploy@vertical\endcsname{12.6}
\expandafter\def\csname stroke@teacher_deploy@speed\endcsname{70}
\expandafter\def\csname stroke@teacher_deploy@healthy\endcsname{65}
\expandafter\def\csname stroke@teacher_deploy@contacts\endcsname{819}
\expandafter\def\csname stroke@teacher_oracle@launch\endcsname{0.041}
\expandafter\def\csname stroke@teacher_oracle@lateral\endcsname{0.39}
\expandafter\def\csname stroke@teacher_oracle@vertical\endcsname{0.7}
\expandafter\def\csname stroke@teacher_oracle@speed\endcsname{100}
\expandafter\def\csname stroke@teacher_oracle@healthy\endcsname{94}
\expandafter\def\csname stroke@teacher_oracle@contacts\endcsname{828}
\newcommand{\StrokeLateralReduction}{71.7}
\newcommand{\StrokeLaunchReduction}{70.6}

%% file: sec/abstract.tex
\begin{abstract}
Billiards robots must translate visual observations into precise
cue--ball contact, where small cue-position or direction errors can
turn a pot into a miss. Achieving this precision with onboard cameras and
an arm-mounted cue requires correcting errors in both aiming and execution.
Depth uncertainty can bias the planned shot direction, while actuator
delay and friction can make the cue deviate from its intended path.
To address these linked challenges, we
present \spoton{}, a mobile billiards robot with head and wrist cameras
and a custom cue mount, integrating perception, planning, navigation,
aiming, and striking as skills that a task agent can orchestrate.
Our coarse-to-fine aiming combines head-view bearing
with wrist-view distance to revise the collision target, then refines cue
direction and placement relative to it. We generate a pose-specific
reference motion for the refined shot and compensate for tracking errors
with learned stroke correction. Distilled from offline trajectory
optimization, this residual policy adjusts joint commands using encoder
feedback. Our robot pots
\textbf{139/175 physical shots} across 35 layouts (\textbf{79.4\%}) and
demonstrates left/right English and high/center/low contact. Controlled
simulations show that coarse-to-fine aiming increases pot rate by
\textbf{15.2 percentage points}, while learned correction reduces
95th-percentile lateral contact error by \textbf{\StrokeLateralReduction\%}
at 0.85\,m/s relative to tracking the same reference motion without correction.
Project page: \href{https://ziwang1105.github.io/spoton-website/}{ziwang1105.github.io/spoton-website/}.
\end{abstract}

%% file: fig/teaser.tex
\begin{figure}[t]
  \centering
  \includegraphics[width=\columnwidth]{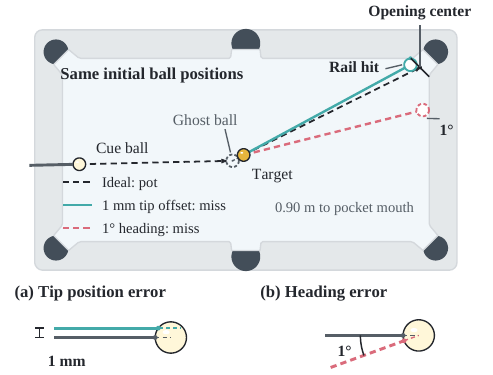}
  \caption{\textbf{Small stroke errors can turn a pot into a miss.}
  For fixed ball positions and a $25^\circ$ cut, ideal aim pots the target.
  Separate 1\,mm tip-offset and $1^\circ$ heading errors instead send it
  into the cushions in simulation. The dashed ghost ball marks cue--object
  contact. Colored target outlines mark first cushion impacts.}
  \label{fig:teaser}
\end{figure}

%% file: sec/introduction.tex
\section{Introduction}
\label{sec:introduction}
Billiards robots provide a stringent test of vision-guided physical
precision. A robot must infer a collision route from table images and
deliver the cue with the appropriate contact point, direction, and speed.
Small errors can turn a pot into a miss (Figure~\ref{fig:teaser}), and
ball motion cannot be corrected after contact. Billiards thus makes the
consequences of perception and control errors directly observable. We seek this precision with onboard cameras and an arm-mounted cue.

Turning a planned shot into the intended impact requires two forms of
accuracy. First, \emph{the collision target and the cue's placement must be
accurate before striking}. Distant depth errors affect estimated ball
positions, while stopping errors after navigation change the cue's
position relative to them. Second, \emph{the moving cue must realize that
contact target}. Different shooting poses require different joint
trajectories for a straight cue path, and actuator delay and friction
introduce tracking errors during acceleration. Precise aiming and precise
stroke execution must therefore work together.

Previous robots address these requirements through visual refinement and
carefully constructed strokes. Deep Green uses overhead ball locations as
references for eye-in-hand cue correction, followed by a linear
stroke~\cite{pr_greenspan2008deepgreen}. For onboard depth sensing,
however, an inaccurate global collision target can remain wrong even
after precise local cue placement. Local measurements must therefore
refine the target itself as well as the cue's position and direction.
PR2 performs mobile play with onboard vision and a programmed wrist stroke
through a mechanical bridge~\cite{survey_middle_berger2013billiardscode}.
TUM optimizes arm configurations to increase achievable stroke speed and
acceleration~\cite{pr_nierhoff2011dual}. Yet a geometrically feasible arm
reference does not eliminate execution errors from delay and friction.
These errors require correction along the planned motion.

To correct ball-geometry errors before aligning the cue, we develop
\emph{coarse-to-fine aiming} in \spoton{}. Head-camera geometry supports
shot selection and navigation, but its depth uncertainty can bias the
collision target. At the selected stance, wrist measurements refine ball
separation while the head view supplies its table-relative direction.
This fusion revises the \emph{ghost-ball center},
the cue-ball center required at collision, and thus the desired shot
direction. Combined head and wrist measurements estimate cue misalignment,
guiding arm or base adjustments against the revised geometry. A final visual
check verifies the contact point and direction.

To execute this target across shooting poses, we develop \emph{learned
stroke correction} around a model-based reference. Inverse kinematics
produces a joint trajectory for the straight cue path. A residual policy
corrects joint commands using encoder history, reference states, and
model-based cue-error
estimates~\cite{ctrl_johannink2019residual,ctrl_silver2018residual}.
An offline optimizer repeatedly simulates complete strokes across poses,
speeds, and actuator dynamics to obtain correction
trajectories~\cite{ctrl_levine2014trajectory,sim_peng2018dynamics}.
Distillation transfers these corrections into a feedback
policy~\cite{rusu2016distillation}. The policy reuses this optimization
across shots while updating corrections from joint measurements at each
control step, avoiding a new residual optimization for every shot.

\spoton{} achieves a \textbf{79.4\%} physical pot rate
(\textbf{139/175 shots}) across 35 layouts spanning pocket type, cut angle,
and travel distance, and demonstrates left/right English and
high/center/low contact. Controlled digital-twin experiments
evaluate the two precision components separately: coarse-to-fine aiming
increases pot rate from \textbf{62.9\%} to \textbf{78.1\%}, while learned
stroke correction reduces 95th-percentile lateral contact error from
\StrokeValue{reference}{lateral} to
\textbf{\StrokeValue{scratch}{lateral}\,mm}
(\textbf{\StrokeLateralReduction\%}) at 0.85\,m/s relative to tracking
the same reference motion without correction. Task-level simulations
further show that an agent can compose these skills into instruction-driven
sequences.

%% file: sec/method.tex
\section{Method}
\label{sec:method}
Figure~\ref{fig:pipeline} shows \spoton{}'s five-stage loop on our robot
platform (Section~\ref{sec:hardware}). Perception builds a ball map
(\ref{sec:table-observations}) for planning to select a shot and stance
(\ref{sec:shot-routes}), which navigation reaches
(\ref{sec:navigation}). Coarse-to-fine aiming refines the contact point
and direction (\ref{sec:aiming}), which define the reference stroke for
learned feedback control (\ref{sec:stroke-learning}). New observations
close the loop, and a task agent can compose these skills
(\ref{sec:skill-framework}).

\subsection{Robot and custom cue mount}
\label{sec:hardware}
Our robot platform uses a MAVER-X4 steerable-wheel base, a vertical lift,
and Archer X7 7-DoF arms, all supplied by HexFellow
(Figure~\ref{fig:hardware}). We integrate a head-mounted ZED~2i for table
observation and a wrist RealSense D435i for local cue-to-ball measurements.
Our custom 3D-printed mount rigidly attaches the cue and wrist camera to
the arm. A seat fixes cue insertion depth, while a split clamp constrains
lateral play and rotation of the tapered shaft. The camera bracket places
the RGB lens beside the shaft with the cue tip in view.
The shared mount supports direct calibration of the cue tip and axis in
the camera frame. Visible shaft edges update the cue's lateral position
in each image.

\input{fig/robot_hardware}
\input{fig/pipeline_20261108}

\subsection{Perception: constructing the belief map}
\label{sec:table-observations}
\label{sec:uncertainty}
Perception converts head RGB-D observations into table-relative ball
centers and identities for planning. Rail-mounted AprilTags~\cite{pr_olson2011apriltag,pr_wang2016apriltag2}
provide table-to-base pose, propagated between detections by wheel
odometry. Joint encoders and the robot model locate the head camera.
A calibrated scale map compensates location-dependent depth bias before
pixels are back-projected into 3D. Fitting the cloth plane then corrects
camera height and tilt.

Filters sized to the projected ball radius detect raised regions, and
ellipse fits refine their outlines. Intersecting each outline's center
ray with the plane one radius above locally measured cloth yields the
3D ball center.

White-balanced color and solid/stripe patterns assign identities, with a
vision-language check for ambiguity. Position and identity match detections
across views, favoring closer observations. The \emph{belief map} stores
ball centers, uncertainty, identities, visibility, and observation times.

\subsection{Planning: selecting a shot and stance}
\label{sec:shot-routes}
From the belief map and pocket geometry, planning selects a ball--pocket
pair, cue direction and speed, and a base stance permitting the complete stroke.
Let
$\mathbf c,\mathbf o_i,\mathbf p_j\in\mathbb R^2$ be cue-ball, object-ball,
and pocket-hole centers in the table plane, and $r$ the ball radius. Lengths
are in meters and bearings in radians. The opening between the jaws bounds departure
directions that carry object ball $i$ into pocket $j$, giving interval
$\Phi_{ij}$. A pocket-entry lookup~\cite{pr_kiefl2024pooltool} also
accounts for jaw-assisted entries.
As illustrated in Figure~\ref{fig:pipeline}, for an ideal collision with departure along midpoint $\phi_0$, the cue-ball center reaches the
\emph{ghost-ball center} $\mathbf g$, one diameter behind the object ball.
This defines incoming bearing $\theta_0$:
\begin{equation}
\begin{aligned}
 \mathbf g&=\mathbf o_i-2r\mathbf u(\phi_0),\qquad
 \phi_0=\operatorname{mid}(\Phi_{ij}),\\
 \theta_0&=\operatorname{atan2}(g_y-c_y,g_x-c_x).
\end{aligned}
\label{eq:ghost}
\end{equation}
Here $\mathbf u(\gamma)=(\cos\gamma,\sin\gamma)^\top$ is a unit vector
at angle $\gamma$, measured counterclockwise from table $x$.

Varying incoming direction gives the permissible interval
$\Theta_{ij}=[\theta^-,\theta^+]$ whose object departures remain in
$\Phi_{ij}$.
We rank candidates by the heading margin
$\tau=\min(\theta_0-\theta^-,\theta^+-\theta_0)$: larger margins tolerate
larger aiming errors. We reject blocked paths and excessive cuts, estimate
speed with a cue-impact and sliding/rolling model~\cite{pr_kiefl2024pooltool},
and penalize cue-ball potting risk.

The designed shooting posture and lift height initialize a search over
nearby base headings and distances. A stance must clear the table and legs
and admit an entire arm trajectory within trained poses and joint,
controller, elbow-displacement, clearance, and speed limits
(Section~\ref{sec:stroke-learning}). The selected base position and yaw
$(x_b^\star,y_b^\star,\psi_b^\star)$ guide navigation. The ball call,
cue heading, tilt, and speed initialize aiming.

\subsection{Navigation: reaching the stance}
\label{sec:navigation}
With the cue raised, navigation follows a collision-free path to the
selected base pose using AprilTag/odometry feedback. Path error, goal
distance, and yaw determine body-frame forward/lateral velocities
$(v_x,v_y)$ in m/s and yaw rate $\omega$ in rad/s. The chassis converts
these to four independently steerable wheels' angles and speeds.
Head images at the stance refresh ball geometry for aiming.

\subsection{Aiming: coarse-to-fine contact refinement}
\label{sec:aiming}
Aiming refines the head-derived shot into a surface contact point
$\mathbf t^\star$ and 3D unit direction $\mathbf d^\star$.
Head-depth bias can corrupt the collision target, while base stopping
errors change cue placement. Wrist observations therefore update both the
target and the cue's estimated pose, first at a raised inspection pose,
then just behind the ball at the \emph{pre-strike pose}. Calibration and
visible shaft edges locate the cue, while depth, ball outlines, and known
radius locate the balls.

\paragraph{Combining head and wrist geometry.}
The head supplies cue-to-object bearing $\alpha_H$ from table $x$.
The wrist supplies horizontal inter-ball distance $\rho_W$ and signed
counterclockwise bearing $\beta_W$ from the forward cue axis to that line,
projected onto the table plane. Replacing the head's
scale-sensitive distance estimate with $\rho_W$, while retaining its
cue center $\mathbf c$, updates object-ball center $\widetilde{\mathbf o}_i$.
Subtracting the relative bearing from the absolute bearing estimates
current cue heading $\widehat\theta_c$:
\begin{equation}
\begin{aligned}
 \widetilde{\mathbf o}_i&=\mathbf c+\rho_W\mathbf u(\alpha_H),\\
 \widehat\theta_c&=\alpha_H-\beta_W.
\end{aligned}
\label{eq:head-wrist-fusion}
\end{equation}
Using $\widetilde{\mathbf o}_i$, we recompute the pocket departure interval,
its midpoint $\widetilde\phi_0$, and ghost center $\widetilde{\mathbf g}$
with Eq.~\ref{eq:ghost}.
Let
$\theta_g$ be the bearing of $\widetilde{\mathbf g}-\mathbf c$ from table $x$
and $\delta_\theta$ the plan's compensation for modeled deflection and
collision effects. Desired cue heading $\theta^\star$ and correction
$e_\theta$ are
\begin{equation}
\begin{aligned}
 \theta^\star&=\operatorname{wrap}(\theta_g+\delta_\theta),\\
 e_\theta&=\operatorname{wrap}(\theta^\star-\widehat\theta_c).
\end{aligned}
\label{eq:visual-aim-correction}
\end{equation}
Here $\operatorname{wrap}$ maps to $[-\pi,\pi)$. Figure~\ref{fig:pipeline}
shows $\delta_\theta=0$, aiming directly at the updated ghost center.
Thus wrist distance $\rho_W$ revises the collision target and desired
heading, while wrist bearing $\beta_W$ refines the current heading.
The correction $e_\theta$ specifies the rotation between them.

\paragraph{Setting and verifying cue placement.}
For a center hit, unit direction $\mathbf d^\star$ combines $\theta^\star$
and planned cue tilt. Both $\mathbf d^\star$ and the locally corrected
cue-ball center $\mathbf c_3$ are expressed in the 3D table frame. They
determine surface contact point $\mathbf t^\star$ and pre-strike tip
position $\mathbf t_a^\star$:
\begin{equation}
 \mathbf t^\star=\mathbf c_3-r\mathbf d^\star,\qquad
 \mathbf t_a^\star=\mathbf t^\star-\ell_a\mathbf d^\star,
\label{eq:tip-contact-target}
\end{equation}
where $\ell_a>0$ is the pre-strike gap behind the surface contact point
along the same line. English and high/low contact shift this line sideways
or vertically in the shooter's frame and recompute its sphere intersection.
Wrist-measured cue placement and tip height
relative to these targets update the arm reference. Small corrections
use the arm, while larger ones request base repositioning within the planning
constraints. Wrist processing excludes shaft occlusion and checks agreement
between image-burst halves and successive measurements before applying
corrections. A fresh wrist check remeasures the resulting position and
heading before passing $(\mathbf t^\star,\mathbf d^\star)$ and speed to striking.

\input{sec/stroke_method_20261114}

\subsection{Connecting the skills in a feedback loop}
\label{sec:skill-framework}
A task agent~\cite{model_openai_gpt4,model_anthropic_opus55,model_gemini2023}
calls these skills from instructions and the belief map. Results and
failure reasons let it request another observation or revise the plan.
After balls settle, perception updates the map for the agent's next action,
closing the execution loop.

Implementation details appear in the appendix.

%% file: fig/robot_hardware.tex
\begin{figure}[t]
  \centering
  \includegraphics[width=\columnwidth]{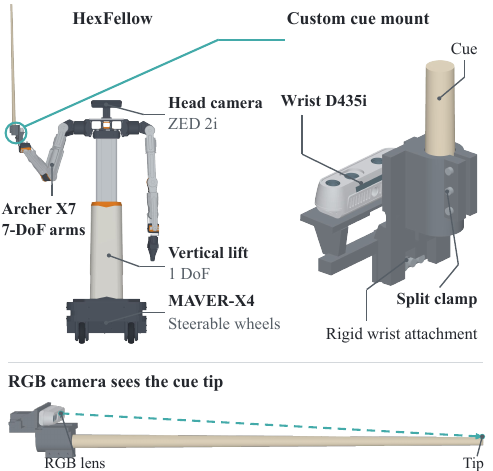}
  \caption{\textbf{Mobile platform and custom cue--camera mount.}
  The camera's RGB view includes the cue tip.}
  \label{fig:hardware}
\end{figure}

%% file: fig/pipeline_20261108.tex
\begin{figure*}[t]
\centering
\includegraphics[width=\textwidth]{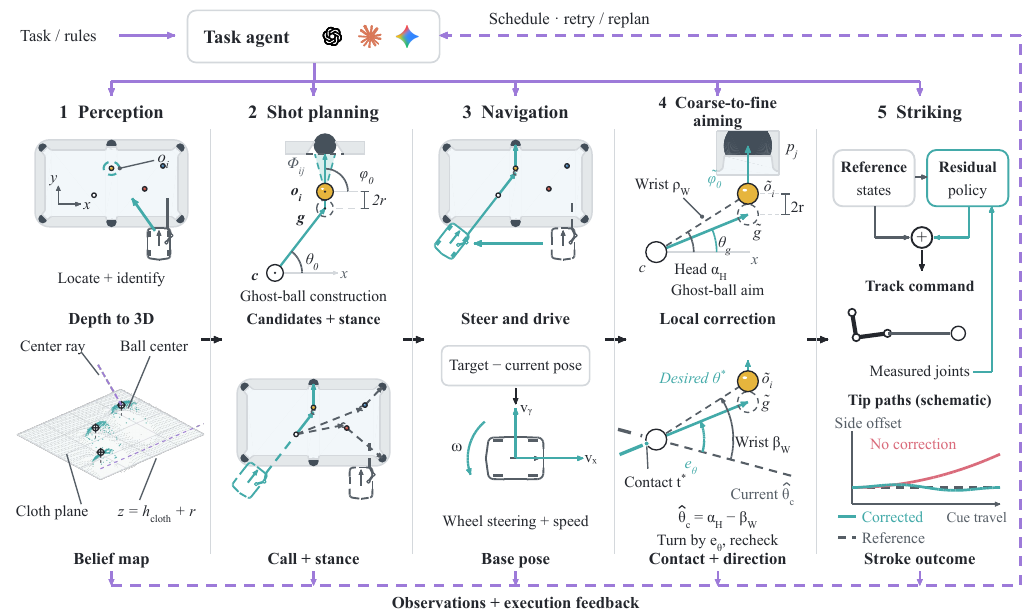}
\caption{\textbf{Five-stage perception-to-contact workflow.}
Head RGB-D observations produce a ball belief map, from which planning selects
a ball--pocket shot and a feasible shooting stance. Navigation brings the robot
to that stance. Coarse-to-fine aiming updates the ghost-ball target using the
head's ball-to-ball bearing and wrist-measured ball separation, then refines the
cue's contact point and direction with wrist feedback. During striking, a learned
residual policy uses joint feedback to compensate for errors in tracking the
resulting reference stroke. A task agent can schedule these skills and use
returned observations and outcomes to retry or replan. Gray dashed routes
denote alternative shots, and the tip paths illustrate stroke correction
schematically.}
\label{fig:pipeline}
\end{figure*}

%% file: sec/stroke_method_20261114.tex
\subsection{Striking: learned stroke correction}
\label{sec:stroke-reference}
\label{sec:stroke-learning}
Striking converts verified contact geometry and speed into joint commands.

\paragraph{Model-based reference generation.}
The aiming outputs $\mathbf t^\star$ and $\mathbf d^\star$ define the
straight tip path $\mathbf p^\star(s)=\mathbf t^\star+s\mathbf d^\star$.
Travel $s$ (meters) is zero at contact, negative behind the ball, and
positive during follow-through. Inverse kinematics solves a pose-specific
joint trajectory along this line, fixing cue orientation and favoring the designed human-like posture.
Cubic interpolation and jerk-limited timing meet the requested speed
within motion, clearance, and posture limits, yielding
reference joint angles $\mathbf q_{{\rm ref},k}\in\mathbb R^7$ (radians)
and velocities $\dot{\mathbf q}_{{\rm ref},k}$ (radians/second) at control
step $k$.

\paragraph{Correcting execution errors.}
Although the reference is geometrically feasible, delay and friction can
make actual joint motion deviate from it. We therefore learn residual
command offsets so the executed motion better tracks the reference~\cite{ctrl_johannink2019residual,ctrl_silver2018residual}.
At each forward-stroke step, policy $\pi_\eta$ with weights $\eta$ predicts
seven normalized joint-offset actions. Its multilayer perceptron has two 128-unit
tanh hidden layers. Inputs include roughly 200\,ms of joint/command history,
encoder-sample age, current and near-future references, shot parameters,
and the previous correction. Encoder-based forward kinematics supplies
tip-position, direction, and velocity errors relative to the reference.
Scaling and smoothing these actions gives $\Delta\mathbf q_k$ (radians),
and time differences give velocity corrections $\Delta\dot{\mathbf q}_k$
(radians/second). The arm controller receives:
\begin{equation}
\begin{aligned}
 \mathbf q_{{\rm cmd},k}&=\mathbf q_{{\rm ref},k}+\Delta\mathbf q_k,\\
 \dot{\mathbf q}_{{\rm cmd},k}&=\dot{\mathbf q}_{{\rm ref},k}
                              +\Delta\dot{\mathbf q}_k.
\end{aligned}
\label{eq:residual-command}
\end{equation}

\paragraph{Learning corrections across shooting poses.}
We train in simulation to cover diverse shooting poses and actuator
dynamics without extensive physical data collection.
Each task specifies a shooting pose, speed, and reference, with randomized
friction, delay, torque bias, and inertia. An offline numerical
teacher~\cite{rusu2016distillation} optimizes an open-loop joint-correction
schedule for each simulated stroke to reduce contact and path errors.
Distillation learns to predict these corrections from robot-available
feedback, without access to the sampled
dynamics parameters.
Of 4.8k tasks, 4.4k yield accepted teachers and references. Forward-stroke
observations from uncorrected and teacher-corrected rollouts, labeled by
time-matched teacher actions, give 219k state--action pairs. We minimize
mean squared action error, split whole tasks 80:20 for training/validation,
and select by validation loss. Test tasks use independent seeds.

%% file: sec/evaluation_all.tex
\section{Experiments}
\label{sec:experiments}
Physical trials use manually placed 57.15\,mm balls on a Hathaway 6\,ft table
($167.64\times83.82$\,cm playfield). Pots require the requested ball and pocket.

\subsection{Physical execution across 35 layouts}
\label{sec:study-r1}
\begingroup
\setlength{\intextsep}{2pt}
\setlength{\columnsep}{9pt}
\input{fig/real_episode_20261108}
\input{fig/r1_geometry_wrapped}
\input{fig/r1_benchmark_20261108}
\looseness=-1
To evaluate shot geometry, we cross three pockets
(left corner, middle side, right corner), three cuts
($\alpha=0^\circ,30^\circ,45^\circ$), cue-center travel distances
$d_c=20/45$\,cm, and object-to-jaw distances $d_o=15/30$\,cm
(Figure~\ref{fig:r1-benchmark}). Excluding the infeasible middle-pocket
$0^\circ$/45/30\,cm combination leaves 35 layouts. Five trials per layout use solid balls 1--5 once each,
with a planned cue-speed cap of 0.85\,m/s.

\looseness=-1
Tables~\ref{tab:r1-layout-outcomes} and~\ref{tab:study-r1} show per-layout
and aggregate outcomes. We observe that (i) \spoton{} pots
\textbf{139/175 shots} (\textbf{79.4\%}, 95\% CI 72.8--84.8\%),
(ii) the middle pocket reaches 54/55 (98.2\%) across the tested cut angles
and cue travel distances, versus 41/60 (68.3\%) and 44/60 (73.3\%) at the
left and right corners, and (iii) the 15\,cm object-distance layouts yield
86/90 pots (95.6\%), compared with 53/85 (62.4\%) at 30\,cm, where
32 of the 36 misses occur.
\par\endgroup

\subsection{Real-robot workflow and cue-ball control}
\label{sec:real-demos}
\label{sec:study-a3}
\looseness=-1
Figure~\ref{fig:real-episode} shows two individual shots from 15-ball scenes.
We observe that (i) belief maps link estimated
balls to ghost-ball routes and predicted cue-ball paths, (ii) the wrist views
compare the initial lowered pose before wrist-guided corrections with final
alignment, and (iii) balls~15 and~3
are potted in the middle and corner pockets, respectively.

\input{fig/spin_evidence_20261108}
\input{fig/spin_vertical_20261115}
\looseness=-1
Figures~\ref{fig:spin-evidence} and~\ref{fig:spin-vertical} demonstrate \textbf{left/right
English and high/center/low contact}. We observe that (i) opposite sidespin
changes the cushion rebound direction, (ii) high/near-center shots follow
into the pocket, reaching its mouth about 1.2/2.1\,s after first object motion,
and (iii) the low-contact cue ball comes to rest about 5.5\,cm from its
position at ball--ball contact.
Encoder-estimated heights are $+0.31r$/$+0.04r$/$-0.52r$
($r$: ball radius).

\input{tables/runtime_recovered_20261114}
\subsection{Physical execution time and observed misses}
\label{sec:runtime}
\label{sec:failure-analysis}
\paragraph{Physical execution time.}
Table~\ref{tab:runtime-recovered} times retained benchmark shots, including
pots and misses, excluding setup and operator waits. 
Median times are 36.7\,s for aiming, 20.9\,s for navigation, and 6.24\,s
for backswing, stroke, and withdrawal.

\paragraph{Failure case analysis.}
Analysis of 35 full-system misses identifies
16 undercuts (too thick), 12 overcuts (too thin), four straight-shot lateral misses, two stopping short at the pocket, and one missing the
object ball. Directional misses predominate (32/35).

\paragraph{Perception supporting coarse-to-fine aiming.}
We conduct some experiments to measure the reliability of our perception system. Across 12 views of five touching balls, head-map outer-center separations exceed
four diameters by 4.0\%. Twenty ten-frame wrist captures at one pose yield
0.34\,mm lateral SD. Color/VLM fusion correctly numbers 89.2\% of
241 annotated ball instances across 21 head-camera scenes.

\input{sec/results_simulation_20261111}
\input{sec/results_stroke_20261111}
\input{sec/results_agent_20261111}

The appendix provides protocols, controller settings,
and extended perception, stroke, and agent analyses.

%% file: fig/real_episode_20261108.tex
\begin{figure*}[t]
  \centering
  \includegraphics[width=\textwidth]{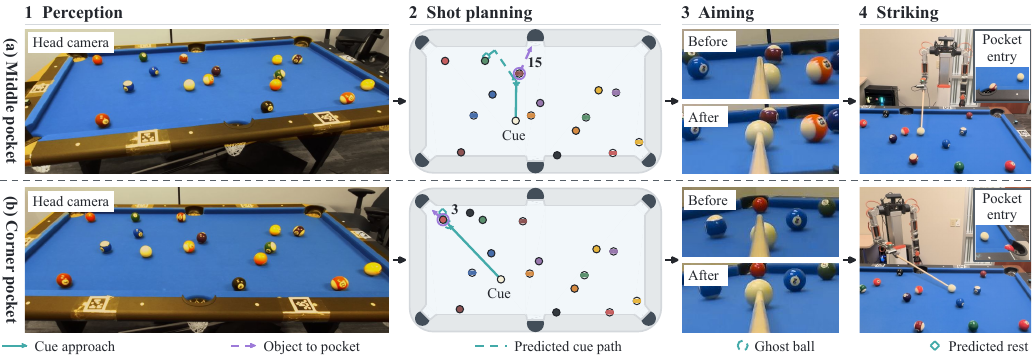}
\caption{\textbf{Two real-robot shots through the same four stages.}
  Each row starts from an independent 15-ball scene. Maps show planned ball
  paths and rest positions. In the wrist views, \emph{Before} is the initial
  pose after lowering the cue, before wrist-guided corrections. \emph{After}
  is final alignment before striking. Insets show pocket entry.}
  \label{fig:real-episode}
\end{figure*}

%% file: fig/r1_geometry_wrapped.tex
\begin{wrapfigure}[12]{R}{134pt}
\centering
\includegraphics[width=\linewidth]{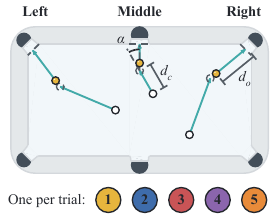}
\caption{Cut $\alpha$, cue travel $d_c$, and object-to-jaw distance $d_o$.}
\label{fig:r1-benchmark}
\end{wrapfigure}

%% file: fig/r1_benchmark_20261108.tex
\begin{table}[t]
\input{tables/r1_layout_outcomes}
\end{table}
\begin{table}[t]
\input{tables/r1_compact}
\end{table}

%% file: tables/r1_layout_outcomes.tex
\begin{minipage}[t]{\columnwidth}
\vspace{0pt}
\captionsetup{type=table}
\centering\small
\setlength{\tabcolsep}{2pt}
\definecolor{RoneHeat0}{HTML}{F0F8F8}
\definecolor{RoneHeat1}{HTML}{CDE9E8}
\definecolor{RoneHeat2}{HTML}{ABD9D8}
\definecolor{RoneHeat3}{HTML}{88C9C9}
\definecolor{RoneHeat4}{HTML}{66BAB9}
\definecolor{RoneHeat5}{HTML}{43AAA9}
\newcommand{\RoneHeat}[1]{\cellcolor{RoneHeat#1}#1}
\caption{Pots per five shots, shaded by count.
Distance from jaws: 15/30\,cm (Figure~\ref{fig:r1-benchmark}).
Dash: infeasible. $\dagger$: aiming study (Table~\ref{tab:aiming-comparison}).}
\label{tab:r1-layout-outcomes}
\begin{tabular*}{\linewidth}{@{\extracolsep{\fill}}cccccccc@{}}
\toprule
Cut & Cue travel & \multicolumn{2}{c}{Left corner}
  & \multicolumn{2}{c}{Middle side} & \multicolumn{2}{c}{Right corner} \\
\cmidrule(lr){3-4}\cmidrule(lr){5-6}\cmidrule(lr){7-8}
$\alpha$ & $d_c$ & 15\,cm & 30\,cm & 15\,cm & 30\,cm & 15\,cm & 30\,cm \\
\midrule
$0^\circ$ & 20\,cm & \RoneHeat{5} & \RoneHeat{5} & \RoneHeat{5} & \RoneHeat{5} & \RoneHeat{5} & \RoneHeat{5} \\
             & 45\,cm & \RoneHeat{4} & \RoneHeat{4} & \RoneHeat{5} & --- & \RoneHeat{5} & \RoneHeat{3} \\
$30^\circ$ & 20\,cm & \RoneHeat{5} & \RoneHeat{4} & \RoneHeat{5} & \RoneHeat{5} & \RoneHeat{5} & \RoneHeat{3} \\
              & 45\,cm & \RoneHeat{2} & \RoneHeat{0} & \RoneHeat{5}$^\dagger$ & \RoneHeat{4} & \RoneHeat{5} & \RoneHeat{0} \\
$45^\circ$ & 20\,cm & \RoneHeat{5} & \RoneHeat{1} & \RoneHeat{5} & \RoneHeat{5} & \RoneHeat{5}$^\dagger$ & \RoneHeat{1} \\
              & 45\,cm & \RoneHeat{5}$^\dagger$ & \RoneHeat{1} & \RoneHeat{5}$^\dagger$ & \RoneHeat{5} & \RoneHeat{5}$^\dagger$ & \RoneHeat{2} \\
\bottomrule
\end{tabular*}
\end{minipage}

%% file: tables/r1_compact.tex
\begin{minipage}[t]{\columnwidth}
\vspace{0pt}
\captionsetup{type=table}
\centering\small
\setlength{\tabcolsep}{2pt}
\caption{Physical pot rates: pocket and distance groups reuse the same
175 shots. Distances follow Figure~\ref{fig:r1-benchmark}. Wilson 95\%
intervals assume independent shots, without within-layout dependence.}
\label{tab:study-r1}
\begin{tabular*}{\linewidth}{@{\extracolsep{\fill}}lccc@{}}
\toprule
Shot group & Pots / shots & Rate & 95\% CI \\
\midrule
Left corner & 41/60 & 68.3\% & [55.8,78.7] \\
Middle side & 54/55 & 98.2\% & [90.4,99.7] \\
Right corner & 44/60 & 73.3\% & [61.0,82.9] \\
\midrule
Object distance 15\,cm & 86/90 & 95.6\% & [89.1,98.3] \\
Object distance 30\,cm & 53/85 & 62.4\% & [51.7,71.9] \\
Cue travel 20\,cm & 79/90 & 87.8\% & [79.4,93.0] \\
Cue travel 45\,cm & 60/85 & 70.6\% & [60.2,79.2] \\
\midrule
\textbf{All 35 layouts} & \textbf{139/175} & \textbf{79.4\%} & [72.8,84.8] \\
\bottomrule
\end{tabular*}
\end{minipage}

%% file: fig/spin_evidence_20261108.tex
\begin{figure*}[t]
  \centering
  \includegraphics[width=\textwidth]{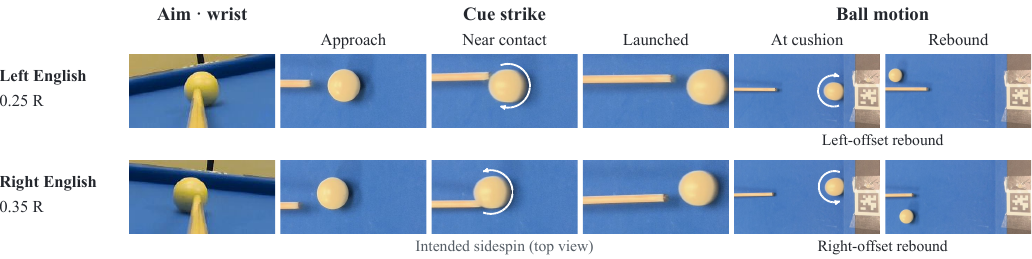}
  \caption{\textbf{Recorded left- and right-English sequences.}
  Each row connects wrist aiming to cue approach, near contact, launch,
  and cushion rebound. Offsets are requested relative to the shooter.
  Ball radius is $R=r$. White arrows illustrate intended sidespin viewed
  from above.}
  \label{fig:spin-evidence}
\end{figure*}

%% file: fig/spin_vertical_20261115.tex
\begin{figure}[t]
  \centering
  \includegraphics[width=\columnwidth]{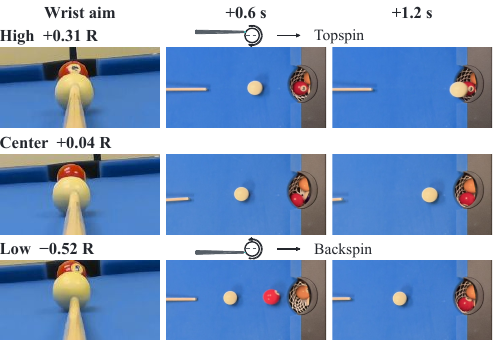}
  \caption{\textbf{High, center, and low contact.}
  Rows pair wrist aim with frames 0.6/1.2\,s after object-ball motion begins.
  Heights are encoder estimates relative to the cue-ball center ($R=r$: ball radius).
  Side-view sketches show above/below-center contact and intended initial spin.}
  \label{fig:spin-vertical}
\end{figure}

%% file: tables/runtime_recovered_20261114.tex
\begin{table}[t]
\centering\small
\setlength{\tabcolsep}{3pt}
\caption{Physical execution time of the wrist-assisted system.
Each stage uses all available timing samples from the retained benchmark shots.
Pose preparation includes retries. p95 denotes the 95th percentile.}
\label{tab:runtime-recovered}
\begin{tabularx}{\columnwidth}{@{}Xrr@{}}
\toprule
Recorded interval & Median (s) & p95 (s) \\
\midrule
Navigation and stance observation & 20.9 & 52.2 \\
Wrist-guided correction and verification & 36.7 & 81.0 \\
\addlinespace[2pt]
Complete pose preparation & 57.3 & 106.7 \\
Backswing, stroke, and withdrawal & 6.24 & 6.93 \\
\bottomrule
\end{tabularx}
\end{table}

%% file: sec/results_simulation_20261111.tex
\input{tables/results_simulation_20261111}
\input{fig/digital_twin_20261116}
\SimulationCalibrationTable
\subsection{Calibrated simulation}
\label{sec:simulation-results}
\looseness=-1
To control placement and measure contact accuracy, the digital twin
(Figure~\ref{fig:digital-twin}) runs deployed code with rendered RGB-D and
joint feedback. Physical strokes calibrate arm friction, inertia, drive gains,
payload, and delay. Drive logs calibrate chassis response, and control logs calibrate timing.
Cameras reproduce measured depth, lighting, registration, and localization
errors. The table uses measured geometry, and
\texttt{pooltool}~\cite{pr_kiefl2024pooltool} models rolling, sliding, and
collisions. Only the evaluator accesses true cue-tip and ball states.

\looseness=-1
Table~\ref{tab:sim-calibration} compares pot rates and 14 held-out
stroke replays against encoder motion. We observe (i) a 1.3-point pot-rate
difference, (ii) joint-angle RMS error of 2.11\,mrad, and (iii) a simulated
control period of 11.2\,ms, within the physical range of 10.6--11.3\,ms.

\SimulationMainTable
\subsection{Coarse-to-fine versus head-only aiming}
\label{sec:study-r2}
\label{sec:study-s3}
\label{sec:study-r5-simulation}
\label{sec:study-r6-simulation}
\looseness=-1
To test coarse-to-fine aiming, we disable wrist corrections, retaining
calibrated head perception and the residual policy (0.85\,m/s cap).
Head-only trials repeat five $\dagger$-marked layouts from
Table~\ref{tab:r1-layout-outcomes} (five shots each), reusing their 5/5
full-system benchmark outcomes.

\looseness=-1
Simulation uses three trials per layout and method with matched starts
and perturbations, counting pre-strike stops. The \emph{benchmark} uses
all 35 layouts with calibrated sensor errors and fixed physics.
\emph{Changed physics} varies table geometry, ball dynamics, strike-speed
transfer, and camera-to-cue calibration. \emph{Harder layouts} uses 12 layouts
extending object distances to 45/60\,cm, cue travel to 80\,cm, or cuts to
$60^\circ$ under benchmark physics.

\looseness=-1
Table~\ref{tab:aiming-comparison} shows outcomes. We observe that
(i) coarse-to-fine aiming raises observed physical and benchmark pot rates
by \textbf{36.0} and \textbf{15.2 percentage points},
(ii) benchmark median cue-heading and lateral contact errors decrease by
\textbf{39.8\%} and \textbf{25.0\%}, and
(iii) coarse-to-fine versus head-only pot rates are 71.4\% versus 61.0\%
under changed physics and 52.8\% versus 36.1\% on harder layouts.

\subsection{Sensitivity to individual sensor errors}
\label{sec:study-s2}
\looseness=-1
To isolate sensor effects, we inject depth-scale, lighting, ball-outline,
head-mount, rail-map, or ball-position errors individually, retaining all
corrections. Perturbation magnitudes follow physical calibration and logs.
\input{fig/results_sensor_sensitivity}
\looseness=-1
Figure~\ref{fig:sensor-sensitivity} shows pot rates over 35 layouts with
three trials each. We observe that (i) ball-position and head-camera pose
errors produce the largest individual drops, from 94.3\% to 81.0\% and
79.0\%, and (ii) depth-scale and lighting errors retain higher pot rates
of 86.7\% and 92.4\%.

%% file: tables/results_simulation_20261111.tex
\newcommand{\SimulationCalibrationTable}{%
\begin{table}[t]
\centering
\caption{Simulation agreement: pot rates (Tables~\ref{tab:study-r1},~\ref{tab:aiming-comparison})
and timing, then held-out simulation--encoder replay errors before/after
actuator calibration. RMS: root mean square.}
\label{tab:sim-calibration}
\small\setlength{\tabcolsep}{3pt}
\begin{tabularx}{\columnwidth}{@{}Xrr@{}}
\toprule
\textbf{Complete system} & Physical & Simulation \\
\midrule
Full-system pot rate & 79.4\% & 78.1\% \\
Head only, five layouts & 16/25 (64\%) & 14/25 (56\%) \\
Mean control period (ms) & 10.6--11.3 & 11.2 \\
\midrule
\textbf{Held-out arm replay} & Nominal & Calibrated \\
\midrule
Joint-angle RMS (mrad) & 5.57 & 2.11 \\
Contact-height RMS (mm) & 10.3 & 3.1 \\
Lateral contact RMS (mm) & 3.98 & 1.48 \\
Follow-through drop RMS (mm) & 22.9 & 5.0 \\
Simulated/physical speed, median & 0.987 & 1.030 \\
\bottomrule
\end{tabularx}
\end{table}}

\newcommand{\SimulationMainTable}{%
\begin{table}[t]
\centering
\caption{Coarse-to-fine versus head-only aiming. Errors are absolute medians
from available simulated strikes, including misses. Cue heading compares
cue azimuth with the true ghost-ball direction, including squirt compensation.
Object heading compares travel just after cue--object collision with the ideal potting direction.
Lateral measures sideways contact-offset error.}
\label{tab:aiming-comparison}
\label{tab:study-r2}
\label{tab:sim-main}
\small\setlength{\tabcolsep}{2.5pt}
\renewcommand{\arraystretch}{0.9}
\begin{tabularx}{\columnwidth}{@{}Xcccc@{}}
\toprule
Aiming & Pots (\%) & \shortstack{Cue\\heading ($^\circ$)} &
\shortstack{Object\\heading ($^\circ$)} & \shortstack{Lateral\\(mm)} \\
\midrule
\multicolumn{5}{@{}l}{\textbf{Real robot: five layouts}} \\
Head only & 16/25 (64.0) & --- & --- & --- \\
Coarse-to-fine & \textbf{25/25 (100)} & --- & --- & --- \\
\midrule
\multicolumn{5}{@{}l}{\textbf{Simulation: benchmark}} \\
Head only & 66/105 (62.9) & 0.88 & 6.43 & 3.04 \\
Coarse-to-fine & \textbf{82/105 (78.1)} & 0.53 & 4.74 & 2.28 \\
\midrule
\multicolumn{5}{@{}l}{\textbf{Simulation: changed physics}} \\
Head only & 64/105 (61.0) & 0.90 & 6.39 & 3.01 \\
Coarse-to-fine & \textbf{75/105 (71.4)} & 0.49 & 3.85 & 2.25 \\
\midrule
\multicolumn{5}{@{}l}{\textbf{Simulation: harder layouts}} \\
Head only & 13/36 (36.1) & 1.16 & 5.83 & 3.76 \\
Coarse-to-fine & \textbf{19/36 (52.8)} & 0.67 & 3.59 & 2.60 \\
\bottomrule
\end{tabularx}
\end{table}}

\newcommand{\SimulationBudgetTable}{%
\begin{table}[t]
\centering
\caption{Sensitivity of the full system to individual sensor errors: 35
layouts $\times$ three seeds per row. All rows retain depth/plane correction,
color-balanced outline localization, head re-observation, and wrist
correction. The combined row excludes the separately tested head-mount
error. Table~\ref{tab:sim-budget-paired} preserves the paired comparison
with the correction bundle disabled.}
\label{tab:sim-budget}
\small\setlength{\tabcolsep}{5pt}
\begin{tabular}{@{}lr@{}}
\toprule
Injected sensor error & Full-system pots \\
\midrule
No added error & 99/105 (94.3\%) \\
Depth scale & 91/105 (86.7\%) \\
Survey map & 93/105 (88.6\%) \\
Lighting & 97/105 (92.4\%) \\
Ball-outline expansion & 88/105 (83.8\%) \\
Per-ball position & 85/105 (81.0\%) \\
Head mounting & 83/105 (79.0\%) \\
Combined measured errors & \textbf{82/105 (78.1\%)} \\
\bottomrule
\end{tabular}
\end{table}}

\newcommand{\SimulationBudgetPairedTable}{%
\begin{table}[t]
\centering
\caption{Pot outcomes under individual sensor errors, with 105 attempts
per condition. Full corrections include scene calibration and wrist
verification. Both are disabled in the comparison. The combined error set
excludes the separately tested head-mount perturbation. Zero-pot conditions
fail to detect the cue ball before attempting a stroke.}
\label{tab:sim-budget-paired}
\small\setlength{\tabcolsep}{3pt}
\begin{tabular}{@{}lcc@{}}
\toprule
Injected error & Full corrections & No corrections \\
\midrule
None & 99/105 (94.3\%) & 98/105 (93.3\%) \\
Depth scale & 91/105 (86.7\%) & 0/105 (0\%) \\
Survey map & 93/105 (88.6\%) & 95/105 (90.5\%) \\
Lighting & 97/105 (92.4\%) & 0/105 (0\%) \\
Ball-outline expansion & 88/105 (83.8\%) & 0/105 (0\%) \\
Per-ball position & \textbf{85/105 (81.0\%)} & 52/105 (49.5\%) \\
Head mounting & 83/105 (79.0\%) & 0/105 (0\%) \\
Combined errors & \textbf{82/105 (78.1\%)} & 0/105 (0\%) \\
\bottomrule
\end{tabular}
\end{table}}

\newcommand{\SimulationDesignTable}{%
\begin{table}[t]
\centering
\caption{Correction effort and observation ablations, with 70 attempts
per condition, including failures. Base moves are mean logged repositionings
per attempt. Time is median elapsed attempt time, including simulated ball
placement and settling. The full system reuses two calibrated-evaluation
seeds. Without ball-outline refinement, observation fails before aiming.
Its short duration does not represent faster successful execution.}
\label{tab:sim-design}
\small\setlength{\tabcolsep}{3pt}
\begin{tabular}{@{}lcrr@{}}
\toprule
Variant & Pots & Base moves & Time (s) \\
\midrule
\spoton{} (full) & 56/70 & 0.57 & 77.2 \\
One wrist frame & 56/70 & 0.64 & 73.0 \\
No reliability checks & 58/70 & 0.44 & 78.2 \\
Arm corrections only & 55/70 & 0.20 & 71.3 \\
Base corrections only & 56/70 & 1.36 & 85.1 \\
No outline refinement & \textbf{0/70} & 0.00 & 2.2 \\
\bottomrule
\end{tabular}
\end{table}}

\newcommand{\SimulationWristTable}{%
\begin{table*}[t]
\centering
\caption{Intermittent wrist-camera disturbances over 70 attempts per condition.
Absolute sideways errors (mm) separate the last wrist-estimated pre-strike
alignment from true contact-offset error at the subsequent strike.
The latter uses simulator geometry relative to the requested offset.
p90 denotes the 90th percentile. Counts include available readings or
strikes, so the groups can differ.}
\label{tab:sim-wrist}
\small\setlength{\tabcolsep}{3pt}
\begin{tabular*}{\textwidth}{@{\extracolsep{\fill}}lc*{8}{r}@{}}
\toprule
& & \multicolumn{4}{c}{Wrist-estimated pre-strike error (mm)} &
\multicolumn{4}{c}{True contact error (mm)} \\
\cmidrule(lr){3-6}\cmidrule(l){7-10}
Condition & Pots & Median & p90 & Max. & Readings & Median & p90 & Max. & Strikes \\
\midrule
No disturbances, full system & 56/70 & 0.25 & 0.70 & 1.14 & 64 & 2.32 & 4.91 & 7.14 & 64 \\
\textbf{Disturbances, full system} & 53/70 & 0.19 & 0.81 & 1.49 & 60 & 1.96 & 4.05 & 5.87 & 60 \\
Disturbances, one wrist frame & 55/70 & 0.22 & 0.83 & 13.58 & 61 & 2.25 & 5.44 & 14.22 & 61 \\
Disturbances, no reliability checks & 55/70 & 0.25 & 2.06 & 8.30 & 63 & 2.55 & 4.46 & 5.83 & 62 \\
\bottomrule
\end{tabular*}
\end{table*}}

%% file: fig/digital_twin_20261116.tex
\begin{figure}[t]
  \centering
  \includegraphics[width=\linewidth]{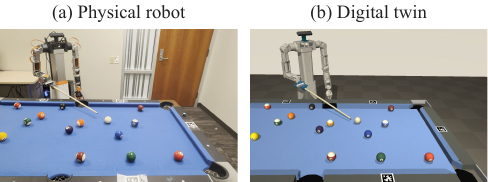}
  \caption{\textbf{Physical platform and digital twin.}
  Recorded ball, base, and joint estimates reconstruct the scene.}
  \label{fig:digital-twin}
\end{figure}

%% file: fig/results_sensor_sensitivity.tex
\begin{figure}[t]
\centering
\includegraphics[width=\linewidth]{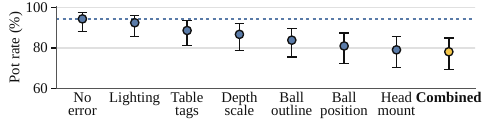}
\caption{\textbf{Sensor errors.} Individual perturbations and their
combination, with 105 attempts each. Combined excludes head-mount error.
Bars show 95\% binomial intervals.}
\label{fig:sensor-sensitivity}
\end{figure}

%% file: sec/results_stroke_20261111.tex
\input{tables/results_stroke_20261111}
\input{fig/results_stroke_validation}
\subsection{Residual correction for precise strokes}
\label{sec:stroke-results}
\looseness=-1
Simulated controllers share 100 held-out poses, references, and sampled
dynamics across three latencies (20/25/35\,ms) and friction scales (0.8/1.0/1.2).
At each speed, 98 poses are feasible, giving \StrokeAttempts{} attempts per controller.
At first forward contact-plane crossing, we measure launch error
(cue yaw plus modeled squirt relative to the planned shot), tip displacement
from the contact target along the cue frame's lateral/up axes, and axial tip speed.
Figure~\ref{fig:stroke-validation} compares corrected and uncorrected tracking
of the same reference. We observe that
(i) at 0.85\,m/s, learned correction reduces launch/lateral p95 by
\textbf{\StrokeLaunchReduction\%}/\textbf{\StrokeLateralReduction\%}, to
$\mathbf{\StrokeValue{scratch}{launch}}^\circ$/\textbf{\StrokeValue{scratch}{lateral}\,mm},
and (ii) median speed approaches the requested value, with its
achieved/requested ratio rising from
\textbf{\StrokeValue{reference}{ratio}} to \textbf{\StrokeValue{scratch}{ratio}}.

\input{tables/stroke_deploy_baselines_20261116} \StrokeDeploymentTable

\looseness=-1
\emph{Reference only} adds no correction. \emph{Per-shot optimization}
computes a schedule under nominal dynamics (25\,ms latency, unit friction),
reused across all nine test conditions. \emph{Tip-error feedback} converts
encoder-derived tip errors into joint corrections. \spoton{} predicts them
from recent feedback. Both update every control step. All retain the arm
controller. The \emph{known-dynamics} optimizer uses actual test parameters.

\looseness=-1
Table~\ref{tab:stroke-deployment} shows that (i) per-shot optimization
achieves smaller launch/lateral errors, while \spoton{} improves vertical
p95 (\StrokeValue{teacher_deploy}{vertical} to \textbf{\StrokeValue{scratch}{vertical}\,mm})
and speed compliance (\StrokeValue{teacher_deploy}{speed}\% to \textbf{\StrokeValue{scratch}{speed}\%}),
and (ii) \spoton{} improves all four metrics over tip-error feedback.
Our residual policy has a median inference time of \textbf{0.016\,ms/update}
on the robot. The per-shot optimization baseline takes a median
\textbf{24.3\,s/shot} on the simulation server.

\StrokeTrainingTable
\subsection{Choosing the stroke-policy training method}
\begingroup\setlength{\parfillskip}{0pt plus 0.5\linewidth}
\looseness=-1
PPO~\cite{schulman2017ppo}, DAgger~\cite{ross2011dagger}, and
distillation~\cite{rusu2016distillation} share the reference generator,
architecture, and training distribution. Table~\ref{tab:stroke-training} reuses
Table~\ref{tab:stroke-deployment}'s task--actuator pairs on an arm model
excluded from training.
\par\endgroup

\looseness=-1
We observe that (i) distillation outperforms PPO on all four metrics,
with the lowest launch/lateral p95 and highest speed compliance
(\StrokeValue{scratch}{speed}\% versus \StrokeValue{ppo160}{speed}\%), and
(ii) DAgger achieves the lowest vertical p95.

%% file: tables/results_stroke_20261111.tex
\newcommand{\StrokeTrainingTable}{%
\begin{table}[t]\centering\footnotesize
\setlength{\tabcolsep}{2pt}
\caption{Training methods using the same 0.85\,m/s tasks and metrics as Table~\ref{tab:stroke-deployment}.}
\label{tab:stroke-training}
\begin{tabularx}{\columnwidth}{@{}Xcccc@{}}\toprule
Method & \shortstack{Launch\\($^\circ$)} & \shortstack{Lateral\\(mm)} & \shortstack{Vertical\\(mm)} & Speed \\\midrule
Reference only & \StrokeValue{reference}{launch} & \StrokeValue{reference}{lateral} & \StrokeValue{reference}{vertical} & \StrokeValue{reference}{speed}\% \\
PPO & \StrokeValue{ppo160}{launch} & \StrokeValue{ppo160}{lateral} & \StrokeValue{ppo160}{vertical} & \StrokeValue{ppo160}{speed}\% \\
DAgger & \StrokeValue{dagger_r3}{launch} & \StrokeValue{dagger_r3}{lateral} & \textbf{\StrokeValue{dagger_r3}{vertical}} & \StrokeValue{dagger_r3}{speed}\% \\
Teacher distillation (ours) & \textbf{\StrokeValue{scratch}{launch}} & \textbf{\StrokeValue{scratch}{lateral}} & \StrokeValue{scratch}{vertical} & \textbf{\StrokeValue{scratch}{speed}\%} \\
\bottomrule\end{tabularx}\end{table}}

%% file: fig/results_stroke_validation.tex
\begin{figure}[t]
\centering
\includegraphics[width=\columnwidth]{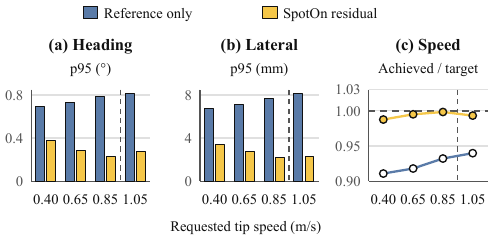}
\caption{\textbf{Residual correction improves stroke tracking.}
Matched tasks and dynamics. Heading: p95 modeled launch error.
Lateral: p95 sideways tip error at contact.
Speed: median achieved/requested ratio.
Dashes separate the 1.05\,m/s test.}
\label{fig:stroke-validation}
\end{figure}

%% file: tables/stroke_deploy_baselines_20261116.tex
\newcommand{\StrokeDeploymentTable}{%
\begin{table}[t]\centering\small\setlength{\tabcolsep}{2pt}\renewcommand{\arraystretch}{0.95}
\caption{Stroke controllers at 0.85\,m/s. Errors: absolute p95 at contact-plane crossings. Speed: percentage of those crossings within $\pm5\%$ of requested tip speed. Bold: best deployable method.}
\label{tab:stroke-deployment}
\begin{tabularx}{\columnwidth}{@{}Xcccc@{}}\toprule
Method & \shortstack{Launch\\($^\circ$)} & \shortstack{Lateral\\(mm)} & \shortstack{Vertical\\(mm)} & Speed \\\midrule
Reference only & \StrokeValue{reference}{launch} & \StrokeValue{reference}{lateral} & \StrokeValue{reference}{vertical} & \StrokeValue{reference}{speed}\% \\
Tip-error feedback & \StrokeValue{feedback_0.1}{launch} & \StrokeValue{feedback_0.1}{lateral} & \StrokeValue{feedback_0.1}{vertical} & \StrokeValue{feedback_0.1}{speed}\% \\
Per-shot optimization & \textbf{\StrokeValue{teacher_deploy}{launch}} & \textbf{\StrokeValue{teacher_deploy}{lateral}} & \StrokeValue{teacher_deploy}{vertical} & \StrokeValue{teacher_deploy}{speed}\% \\
\spoton{} & \StrokeValue{scratch}{launch} & \StrokeValue{scratch}{lateral} & \textbf{\StrokeValue{scratch}{vertical}} & \textbf{\StrokeValue{scratch}{speed}\%} \\
\midrule
\shortstack[l]{Optimizer (known dynamics)} & \StrokeValue{teacher_oracle}{launch} & \StrokeValue{teacher_oracle}{lateral} & \StrokeValue{teacher_oracle}{vertical} & \StrokeValue{teacher_oracle}{speed}\% \\
\bottomrule\end{tabularx}\end{table}}

\newcommand{\StrokeDeploymentDetailTable}{%
\begin{table*}[t]\centering\small\setlength{\tabcolsep}{4pt}
\caption{Simulated controller comparison by information available to the correction mechanism. At each speed, 98 of 100 tasks are admitted, giving 882 attempts per method across nine actuator settings. Errors and speed compliance use recorded contacts. Healthy rates use all attempts. Bold compares deployable methods.}
\label{tab:stroke-deployment-detail}
\begin{tabularx}{\textwidth}{@{}Xccccccc@{}}\toprule
Method & \shortstack{Request\\(m/s)} & Contacts & \shortstack{Launch p95\\($^\circ$)} & \shortstack{Lateral p95\\(mm)} & \shortstack{Vertical p95\\(mm)} & \shortstack{Speed within\\$\pm5\%$} & \shortstack{Healthy\\(\%)} \\\midrule
\multicolumn{8}{@{}l}{\emph{Fixed correction schedules}}\\
Reference only & 0.65 & 828 & 0.733 & 7.10 & 8.5 & 32\% & 30\% \\
Reference only & 0.85 & \StrokeValue{reference}{contacts} & \StrokeValue{reference}{launch} & \StrokeValue{reference}{lateral} & \StrokeValue{reference}{vertical} & \StrokeValue{reference}{speed}\% & \StrokeValue{reference}{healthy}\% \\
Per-shot optimization & 0.65 & 828 & \textbf{0.182} & \textbf{1.75} & 9.7 & 72\% & 67\% \\
Per-shot optimization & 0.85 & \StrokeValue{teacher_deploy}{contacts} & \textbf{\StrokeValue{teacher_deploy}{launch}} & \textbf{\StrokeValue{teacher_deploy}{lateral}} & \StrokeValue{teacher_deploy}{vertical} & \StrokeValue{teacher_deploy}{speed}\% & \StrokeValue{teacher_deploy}{healthy}\% \\
\midrule
\multicolumn{8}{@{}l}{\emph{Encoder feedback}}\\
Tip-error feedback ($k=0.03$) & 0.65 & 828 & 0.470 & 4.53 & 8.9 & 31\% & 29\% \\
Tip-error feedback ($k=0.03$) & 0.85 & \StrokeValue{feedback_0.03}{contacts} & \StrokeValue{feedback_0.03}{launch} & \StrokeValue{feedback_0.03}{lateral} & \StrokeValue{feedback_0.03}{vertical} & \StrokeValue{feedback_0.03}{speed}\% & \StrokeValue{feedback_0.03}{healthy}\% \\
Tip-error feedback ($k=0.06$) & 0.65 & 828 & 0.314 & 3.36 & 9.6 & 31\% & 29\% \\
Tip-error feedback ($k=0.06$) & 0.85 & \StrokeValue{feedback_0.06}{contacts} & \StrokeValue{feedback_0.06}{launch} & \StrokeValue{feedback_0.06}{lateral} & \StrokeValue{feedback_0.06}{vertical} & \StrokeValue{feedback_0.06}{speed}\% & \StrokeValue{feedback_0.06}{healthy}\% \\
Tip-error feedback ($k=0.10$) & 0.65 & 828 & 0.513 & 5.51 & 10.3 & 31\% & 29\% \\
Tip-error feedback ($k=0.10$) & 0.85 & \StrokeValue{feedback_0.1}{contacts} & \StrokeValue{feedback_0.1}{launch} & \StrokeValue{feedback_0.1}{lateral} & \StrokeValue{feedback_0.1}{vertical} & \StrokeValue{feedback_0.1}{speed}\% & \StrokeValue{feedback_0.1}{healthy}\% \\
Tip-error feedback ($k=0.20$) & 0.65 & 828 & 0.676 & 6.93 & 11.5 & 30\% & 28\% \\
Tip-error feedback ($k=0.20$) & 0.85 & \StrokeValue{feedback_0.2}{contacts} & \StrokeValue{feedback_0.2}{launch} & \StrokeValue{feedback_0.2}{lateral} & \StrokeValue{feedback_0.2}{vertical} & \StrokeValue{feedback_0.2}{speed}\% & \StrokeValue{feedback_0.2}{healthy}\% \\
\spoton{} & 0.65 & 828 & 0.287 & 2.72 & \textbf{6.2} & \textbf{92\%} & \textbf{86\%} \\
\spoton{} & 0.85 & \StrokeValue{scratch}{contacts} & \StrokeValue{scratch}{launch} & \StrokeValue{scratch}{lateral} & \textbf{\StrokeValue{scratch}{vertical}} & \textbf{\StrokeValue{scratch}{speed}\%} & \textbf{\StrokeValue{scratch}{healthy}\%} \\
\midrule
\multicolumn{8}{@{}l}{\emph{Known sampled test dynamics}}\\
Optimizer (known dynamics) & 0.65 & 828 & 0.121 & 1.06 & 1.3 & 100\% & 94\% \\
Optimizer (known dynamics) & 0.85 & \StrokeValue{teacher_oracle}{contacts} & \StrokeValue{teacher_oracle}{launch} & \StrokeValue{teacher_oracle}{lateral} & \StrokeValue{teacher_oracle}{vertical} & \StrokeValue{teacher_oracle}{speed}\% & \StrokeValue{teacher_oracle}{healthy}\% \\
\bottomrule
\end{tabularx}\end{table*}}

%% file: sec/results_agent_20261111.tex
\input{tables/results_agent_20261111}
\subsection{Task-level composition of robot skills}
\label{sec:study-a1}
\label{sec:study-a2}
\begingroup\setlength{\parfillskip}{0pt plus 0.5\linewidth}
\looseness=-1
To test skill composition, Claude Opus~5.5~\cite{model_anthropic_opus55}
and task-specific scripts share five simulated starts per task,
robot skills, and calibrated images. Tasks clear four balls freely or in order
(12-shot caps), or pot two targets consecutively (two-shot cap).
Both may re-observe twice per shot. Only the referee accesses simulator truth.
The agent checks identity using calibrated camera colors.
A workflow requires usable observations, an accepted plan, matching aim,
and a sensor-confirmed stroke.
\par\endgroup

\looseness=-1
Table~\ref{tab:agent-real-stack} shows that (i) both controllers complete
the workflow in 13/15 starts, and (ii) the agent records 19 pots and 3/15
completed tasks, one in each task type, versus 13 pots and 1/15 for scripts.

%% file: tables/results_agent_20261111.tex
\begin{table}[t]
\centering\footnotesize
\setlength{\tabcolsep}{2pt}
\caption{Skill composition on five paired starts per task. Workflow:
at least one perception--plan--aim--stroke chain. Pots: total object balls
potted without a scratch or order violation. Tasks: entire objectives completed.}
\label{tab:agent-real-stack}
\begin{tabularx}{\columnwidth}{@{}Xcccccc@{}}
\toprule
 & \multicolumn{3}{c}{Agent} & \multicolumn{3}{c}{Script} \\
\cmidrule(lr){2-4}\cmidrule(l){5-7}
Task & Workflow & Pots & Tasks & Workflow & Pots & Tasks \\
\midrule
Clear four & 5/5 & 9 & 1/5 & 5/5 & 6 & 0/5 \\
Four in order & 3/5 & 7 & 1/5 & 4/5 & 4 & 0/5 \\
Two in sequence & 5/5 & 3 & 1/5 & 4/5 & 3 & 1/5 \\
\midrule
Total & 13/15 & 19 & 3/15 & 13/15 & 13 & 1/15 \\
\bottomrule
\end{tabularx}
\end{table}

%% file: sec/related_work.tex
\section{Related Work}
\label{sec:related-work}

\paragraph{Physical billiards robots.}
Early robots use dedicated cue-positioning mechanisms~\cite{survey_alian2004_roboshark,pr_greenspan2008deepgreen,survey_ho2007_snooker}.
Deep Green uses overhead ball locations as references for
gantry-mounted eye-in-hand servoing: it aligns a straight shot,
then transforms the cue around the cue-ball center to set cut angle and
spin. A linear actuator executes the stroke~\cite{pr_greenspan2008deepgreen}.
TUM's mobile dual-arm robot uses ceiling-camera observation,
coarse-to-fine positioning, and gimbal-supported cue
motion~\cite{pr_nierhoff2011dual}, extending to multistroke strategy and
opponent modeling~\cite{pr_nierhoff2012strategic,pr_nierhoff2016opponent}.
PR2 uses onboard vision, post-navigation re-observation, and a programmed wrist stroke through a mechanical
bridge~\cite{survey_middle_berger2013billiardscode}.
In \spoton{}, wrist-measured ball separation updates the selected ball-pair
geometry and ghost-ball target. Absolute head-view and cue-relative
wrist-view bearings estimate the current cue heading before contact
alignment. We learn tracking corrections for an arm-held cue, without
separate guides or linear strikers. Passive rail markers register the table,
not balls.
Table~\ref{tab:prior-platforms} in the appendix compares these platforms.

\paragraph{Impact planning and learned control.}
PickPocket and CUECARD study stochastic shot
search~\cite{pr_smith2007pickpocket,pr_archibald2009cuecard}. Robotic
ball-positioning targets post-collision states~\cite{pr_mathavan2016positioning}.
Physical models capture event sequences, cushion impacts, and
friction~\cite{pr_leckie2006simulator,pr_mathavan2010cushion,pr_mathavan2014friction}.
Our planner combines pocket tolerance, occlusion, cue clearance, and whole-stroke
reachability. HITTER~\cite{sport_su2026hitter} and other robotic racket
sports~\cite{sport_ma2023feedforward,sport_ma2025badminton,sport_zaidi2023esther}
couple motion planning with dynamic execution. Iterative learning
control corrects repeated motions from prior tracking
errors~\cite{ctrl_arimoto1984learning,ctrl_bristow2006ilc}. Residual policies
correct an existing controller~\cite{ctrl_johannink2019residual,ctrl_silver2018residual}.
Trajectory optimization supplies supervision~\cite{ctrl_levine2013gps,ctrl_levine2014trajectory},
while distillation transfers behavior to compact policies~\cite{rusu2016distillation}.
We distill pose-specific numerical stroke corrections into a joint-feedback
policy, comparing reward-based learning~\cite{schulman2017ppo} and
student-rollout labeling~\cite{ross2011dagger}. Visual/dynamics
randomization~\cite{sim_tobin2017randomization,sim_peng2018dynamics} and
real-data adaptation~\cite{sim_chebotar2019simopt} address transfer error.

\paragraph{Composition of robot skills.}
SayCan selects skills using language relevance and predicted
feasibility~\cite{ag_saycan}. Code as Policies, ProgPrompt, and Instruct2Act
compose perception and action
APIs~\cite{ag_code_as_policies,ag_progprompt,ag_instruct2act}.
CaP-X benchmarks such coding agents across abstraction and feedback
settings~\cite{ag_capx}.
Text2Motion checks geometric feasibility~\cite{ag_text2motion}, while
VoxPoser turns language into spatial objectives for motion
planning~\cite{ag_voxposer}.
Other systems revise plans from execution feedback~\cite{ag_inner_monologue,ag_reflect,ag_doremi},
request help under uncertainty~\cite{ag_knowno}, or personalize mobile
manipulation~\cite{ag_tidybot}.
\spoton{} exposes five precision skills to a task agent, with feasibility
checks and control inside each skill.

%% file: sec/conclusion.tex
\section{Conclusion}
\label{sec:conclusion}
\spoton{} uses onboard head/wrist measurements to refine both collision
geometry and cue alignment, then applies learned stroke corrections to
execute the refined contact target. It pots 139/175 physical shots
(79.4\%).
Controlled simulations show improved potting with coarse-to-fine aiming
and reduced contact error with learned stroke correction.
The same perception and motion skills support
instruction-driven agent execution with visual feedback.

%% file: sec/acknowledgments.tex
\acknowledgments{
  This work was performed in the FHL Vive Center for Enhanced Reality and was supported by the program ``Design of Robustly Implementable Autonomous and Intelligent Machines (TIAMAT),'' Defense Advanced Research Projects Agency award number HR00112490425.
}

%% file: sec/appendix_implementation_20261114.tex
\section{Implementation and training details}
\label{sec:appendix-implementation}
\subsection{Cue and camera mounting}
The printed assembly in Figure~\ref{fig:hardware} combines the arm interface,
cue clamp, and camera bracket. M4 fasteners attach it to the wrist flange.
Three M3 bolts close a split collar whose 22.3\,mm bore and 4.5\,mm slot
clamp the approximately 21.2\,mm shaft root. An axial seat fixes insertion
depth. The RGB lens views the tip and adjacent ball surface beside the
shaft, enabling cue-axis and tip calibration in the camera frame.
Visible shaft edges refine lateral alignment during aiming.

\subsection{Perception and aiming parameters}
\label{sec:appendix-perception}

\paragraph{Rail-mounted AprilTags.}
Six AprilTags (tag36h11, 56\,mm black squares) are fixed to the rail tops,
two on each long rail and one on each short rail. A setup survey jointly
fits tag and camera poses from corners detected in multiple head-camera
views, using the nominal rail layout as a prior. At runtime, tag detections
and encoder-derived camera-to-base transforms locate the robot relative
to this table map. Wheel odometry propagates the pose between detections
(Equation~\ref{eq:pose-fusion}). Tags register the table, while head and
wrist images locate balls.

\paragraph{Calibration and geometric fitting.}
Separate head-depth calibration uses 146 views from four sessions, a 150\,mm calibration tag,
and 154 image cells of 40 pixels with at least 200 samples each.
For leveling, points lie at least 6\,cm inside cushion noses and within
15\,cm of nominal cloth height. Five plane fits retain absolute residuals below the larger of 4\,mm or
three times their median absolute value.
The raised-ball mask supplies contours with at least five points.
Ellipse-center shifts exceeding the projected radius revert to the proposal.
Equation~\ref{eq:head-ball-center} maps accepted centers to 3D.
Wrist calibration refines CAD geometry with the cue silhouette, cue-ball
touches for axial position, a cloth tag for depth offset, and a ball-scaled
side image for vertical offset. Shaft edges update lateral alignment.

Wrist cloth fitting uses RANSAC with a 4\,mm inlier band and least-squares
refinement. Known-radius cue-ball fitting constrains the center one radius
above cloth. It combines sphere-to-depth and outline-ray tangency residuals,
scaled by 0.5\,mm and 0.3 pixels, using soft-L1 scale 2 and three outline
reassignments. Lateral refinement holds depth-derived range fixed and
searches $\pm12$\,mm in 0.25\,mm steps, excluding shaft, occluded arcs,
and lower shadow. It requires at least 30 visible samples and 30\% edge support.
Targets use cloth-constrained depth fitting and the same outline refinement.
Distant or missing-depth targets use a color-selected outline ray intersected
with the ball-center plane.

\paragraph{Observation and correction thresholds.}
The aiming loop uses the following parameters.
Wrist checks aggregate up to $N_W=10$ frames. Burst-half lateral and
tip-height estimates must agree within $\tau_{\rm rep}=2.5$\,mm, and
accepted cue-ball centers within $\tau_{\rm ball}=35$\,mm in the
base-frame horizontal plane. During raised-pose aiming, cumulative yaw
or lateral corrections above $\tau_{\rm arm,\theta}=0.8^\circ$ or
$\tau_{\rm arm,y}=5$\,mm trigger base repositioning while the budget of
three repositionings per aim remains. Afterward, the arm can absorb remaining
corrections subject to posture and feasibility constraints.
While this budget remains, the first individual correction exceeding
$2^\circ$ or 20\,mm also triggers fresh base localization before repositioning.
Pre-strike convergence targets are
5/1/2\,mm in forward/lateral/height error. Final acceptance requires
placement errors within $(\tau_x,\tau_y,\tau_z)=(5,1,4)$\,mm and
mean heading error within $\tau_\theta=0.15^\circ$,
using up to three recent heading measurements. Static hold correction uses
gain 0.5, lateral/vertical tolerances of 1/2\,mm, and a 6\,mm stop-error cap.
The raised observation and pre-strike poses allow six and eight correction
rounds, respectively, with bounded retakes. A straight-shot target hidden
behind the cue ball retains the earlier accepted wrist direction, or the
converged head direction if no wrist target bearing was available.

\paragraph{Ball-identity fusion.}
The offline identification comparison accepts a VLM prediction when its
reported confidence is at least 0.7. Otherwise it uses color prototypes.

\input{sec/appendix_method_details_20261114}
\input{sec/appendix_spin_control_20261114}
\subsection{Reference and residual-policy reproduction}
\input{sec/stroke_repro_20261114}

%% file: sec/appendix_method_details_20261114.tex
\subsection{Geometric definitions and derivations}
\label{sec:appendix-method-details}
Head images yield table-frame ball centers. Head bearing and wrist range
refine the ghost-ball target, while wrist bearing estimates cue heading.
The corrected contact point and direction then define the reference joint motion.
The equations below expand each step. Lengths are in meters and bearings
in radians unless stated otherwise.

\paragraph{Head-depth calibration.}
For pixel column and row $(u,v)$ in an image of width $W$ and height $H$,
we correct optical-axis depth $z$ using
\begin{equation}
 z'=z\sum_{i+j\leq2}a_{ij}x^iy^j,\qquad
 x=2u/W-1,\quad y=2v/H-1.
 \label{eq:head-depth-calibration}
\end{equation}
Coordinates $x,y$ and the six coefficients $a_{ij}$ are dimensionless,
with nonnegative powers $i,j$. Perspective-n-point estimation of a flat tag
defines the cloth plane. We fit cell medians of ray--plane depth divided
by observed depth, using least squares and boundary values outside the
fitted region. Each proposal's nearest-center region bounds its ellipse fit.

\paragraph{Recovering a ball center from the head image.}
Let $K$ be the head camera's intrinsic matrix, $R$ its camera-to-table
rotation, and $\mathbf t$ its origin in table coordinates after cloth
leveling. For a refined image center
$(u,v)$, its table-frame ray direction and ball center are
\begin{equation}
\begin{aligned}
 \mathbf v_{uv}&=R K^{-1}(u,v,1)^\top,\\
 \mathbf b&=\mathbf t+
 \frac{h_{\rm cloth}+r-t_z}{v_{uv,z}}\,\mathbf v_{uv}.
\end{aligned}
\label{eq:head-ball-center}
\end{equation}
Here $h_{\rm cloth}$ is calibrated cloth height after leveling, $r$ is ball
radius, and subscript $z$ selects the vertical component. Local cloth
estimates form the detection mask. Ray intersection with
$z=h_{\rm cloth}+r$ supplies the belief map's planar ball centers.
Only downward rays with a positive intersection distance are retained.

\paragraph{From cue heading to first contact.}
\label{sec:appendix-contact}
For ball--pocket pair $(i,j)$, Section~\ref{sec:shot-routes} defines centers
$\mathbf c,\mathbf o_i,\mathbf p_j$, radius $r$, object-departure interval
$\Phi_{ij}$, and nominal cue bearing $\theta_0$. To recover the permissible
incoming interval, let $\mathbf r_{co}=\mathbf o_i-\mathbf c$. At trial bearing
$\theta$, first contact is
\begin{equation}
\begin{aligned}
 d_{\parallel}&=\mathbf r_{co}^\top\mathbf u(\theta),\qquad
 \Delta_{\rm hit}=(2r)^2-\|\mathbf r_{co}\|^2+d_{\parallel}^2,\\
 \mathbf h(\theta)&=\mathbf c+(d_{\parallel}-\sqrt{\Delta_{\rm hit}})\mathbf u(\theta),\\
 \phi(\theta)&=\operatorname{atan2}(o_{i,y}-h_y,o_{i,x}-h_x).
\end{aligned}
\label{eq:first-contact-map}
\end{equation}
Here $d_{\parallel}$ projects center separation onto the cue path,
$\Delta_{\rm hit}$ is the squared intersection margin, $\mathbf h$ is the
cue-ball center at contact, and $\phi$ is object departure bearing.
Rejecting nonpositive $\Delta_{\rm hit}$ or nonpositive travel
$d_{\parallel}-\sqrt{\Delta_{\rm hit}}$ gives the connected incoming
interval $\Theta_{ij}=[\theta^-,\theta^+]$ around $\theta_0$ with
$\phi(\theta)\in\Phi_{ij}$. Endpoints use one unwrapped angular branch.
Subscripts $x,y$ select table coordinates. Its conservative margin is
\begin{equation}
 \tau=\min(\theta_0-\theta^-,\theta^+-\theta_0)
 \label{eq:shot-tolerance}
\end{equation}

\paragraph{Table-relative base pose.}
Let $T_{AB}$ transform coordinates from frame $B$ to frame $A$, with
$T,B,O$ denoting table, base, and odometry frames. At time $t$, the last
fiducial anchor from time $t_f$ is propagated by
\begin{equation}
 \widehat T_{TB}(t)=T_{TB}(t_f)T_{OB}(t_f)^{-1}T_{OB}(t).
 \label{eq:pose-fusion}
\end{equation}
The hat denotes the propagated estimate. Navigation checks pose freshness,
arrival, and rest. Near rails, footprint clearance can require turning
before moving inward.

\paragraph{Wrist measurement coordinates.}
In the wrist-camera frame (subscript $W$), let $\mathbf n$ be the upward
unit cloth normal, $\mathbf d_W$ the unit cue direction projected onto cloth,
and $\mathbf l=\mathbf n\times\mathbf d_W$ the shooter's left. For
three-dimensional cue/target centers $\mathbf c_W,\mathbf o_W$ and tip
$\mathbf t_W$, the measurements are
\begin{equation}
 \begin{aligned}
 (d_f,d_l,d_u)^\top&=[\mathbf d_W,\mathbf l,\mathbf n]^\top(\mathbf c_W-\mathbf t_W),\\
 (v_f,v_l)^\top&=[\mathbf d_W,\mathbf l]^\top(\mathbf o_W-\mathbf c_W),\\
 \rho_W&=\sqrt{v_f^2+v_l^2},\quad
 \beta_W=\operatorname{atan2}(v_l,v_f).
 \end{aligned}
 \label{eq:wrist-measurements}
\end{equation}
Distances $d_f,d_l,d_u$ locate the cue ball forward, left, and above the tip.
The target has forward/left displacement $v_f,v_l$, range $\rho_W$, and
cue-relative bearing $\beta_W$. With tip height $h_{\rm tip}$ above cloth
and requests denoted by $\star$, placement errors are
$e_x=d_f-d_f^\star$, $e_y=d_l-d_l^\star$, and
$e_z=h_{\rm tip}-h_{\rm tip}^\star$. Positive errors mean the ball is farther
forward or left relative to the tip, or the tip is too high.

\paragraph{Refining the collision target.}
\label{sec:appendix-ghost-update}
For the selected ball--pocket call, evaluate head-map target $\mathbf o_i$
and fused target $\widetilde{\mathbf o}_i$ from
Eq.~\ref{eq:head-wrist-fusion}, holding cue center $\mathbf c$, pockets,
and other balls fixed. Recompute each departure interval and place its
ghost center one diameter behind the target along the interval midpoint.
Let $\theta_{g,H}$ and $\theta_g$ be the respective cue-to-ghost bearings.

To retain the collision-model correction in planned heading
$\theta_{\rm plan}$, add only the geometric heading change:
\begin{equation}
\begin{aligned}
 \theta^\star
 &=\operatorname{wrap}\!\left(\theta_{\rm plan}
       +\operatorname{wrap}(\theta_g-\theta_{g,H})\right),\\
 \delta_\theta
 &=\operatorname{wrap}(\theta_{\rm plan}-\theta_{g,H}).
\end{aligned}
\label{eq:retained-aim-offset}
\end{equation}
This equals $\operatorname{wrap}(\theta_g+\delta_\theta)$ in
Eq.~\ref{eq:visual-aim-correction}, with fixed $\delta_\theta$.

\input{sec/appendix_reference_planning_20261115}

\paragraph{Student objective.}
For dataset $\mathcal D$ of policy states $\mathbf s$
(Section~\ref{sec:stroke-policy-details}) and seven-dimensional normalized
teacher actions $\mathbf a^\star$, student weights $\eta$ minimize
\begin{equation}
 \mathcal L(\eta)=\frac{1}{7|\mathcal D|}
 \sum_{(\mathbf s,\mathbf a^\star)\in\mathcal D}
 \|\pi_{\eta}(\mathbf s)-\mathbf a^\star\|_2^2.
 \label{eq:stroke-supervised}
\end{equation}
Here $|\mathcal D|$ counts state--action pairs. Teacher actions correct each
pose-specific reference.

%% file: sec/appendix_reference_planning_20261115.tex
\paragraph{Contact pose and inverse kinematics.}
\label{sec:stroke-reference-details}
The pose parameters $\boldsymbol\xi$ specify lateral, forward, and vertical
tip offsets, yaw offset, downward cue elevation, and lift height.
Offsets/yaw are relative to the designed contact pose, while elevation/lift
are absolute. Forward follows the nominal horizontal cue direction,
lateral points left, and vertical follows base up. With base, lift, and
other arm fixed, $f_p(\mathbf q)\in\mathbb R^3$ and
$f_R(\mathbf q)\in SO(3)$ map seven arm angles to base-frame tip pose,
where $SO(3)$ is the set of 3D rotation matrices.
For target $(\mathbf p^\dagger,R^\dagger)$ and posture prior $\mathbf q_a$,
\begin{equation}
\begin{aligned}
 \mathbf e_p&=f_p(\mathbf q)-\mathbf p^\dagger,\\
 \mathbf e_R&=\operatorname{Log}((R^\dagger)^\top f_R(\mathbf q))^\vee,\\
 \mathcal L_{\rm IK}(\mathbf q,\mathbf p^\dagger,R^\dagger,\mathbf q_a)
 &=\|w_p\mathbf e_p\|^2+\|w_R\mathbf e_R\|^2\\
 &\quad+\|D(\mathbf q-\mathbf q_a)\|^2 .
\end{aligned}
\label{eq:reference-ik-objective}
\end{equation}
Here $\operatorname{Log}(\cdot)^\vee$ is the three-component rotation
vector in radians. The residual scales are $w_p=100\,\mathrm m^{-1}$,
$w_R=5\,\mathrm{rad}^{-1}$. The diagonal entries of $D$ are
$0.001\,\mathrm{rad}^{-1}$ for the four shoulder/elbow joints and
$0.01\,\mathrm{rad}^{-1}$ for the three wrist joints.
Transforming aiming target $\mathbf t^\star$ to the base frame gives
$\bar{\mathbf p}_0$.
Rotation $\bar R_0$ adjusts the designed posture $\mathbf q_{\rm des}$
in yaw/pitch to the requested direction, retaining the camera above the
shaft. Contact IK solves
\begin{equation}
\begin{aligned}
 \mathbf q_0&=\underset{\mathbf q\in\mathcal Q_c}{\operatorname{argmin}}\,
 \mathcal L_{\rm IK}(\mathbf q,\bar{\mathbf p}_0,\bar R_0,\mathbf q_{\rm des}),\\
 \mathcal Q_c&=\{\mathbf q:\mathbf q_{\min}+\mu\mathbf 1
 \leq\mathbf q\leq\mathbf q_{\max}-\mu\mathbf 1\},
\end{aligned}
\label{eq:reference-contact-ik}
\end{equation}
by bounded local least squares initialized at $\mathbf q_{\rm des}$.
Here $\mathbf q_{\min},\mathbf q_{\max}$ are native bounds,
$\mu=0.05$\,rad, and $\mathbf1$ is the all-ones vector.

\paragraph{From the cue line to a joint path.}
The solved contact frame $\mathbf p_0=f_p(\mathbf q_0)$,
$R_0=f_R(\mathbf q_0)$ anchors the base-frame path, denoted by subscript $B$,
within IK tolerance. Local $+z$ points forward along the cue, giving
$\mathbf d_0=R_0(0,0,1)^\top$:
\begin{equation}
 \mathbf p_B^\star(s)=\mathbf p_0+s\mathbf d_0,\quad
 R_B^\star(s)=R_0,\quad s\in[-b,\ell].
 \label{eq:stroke-spatial}
\end{equation}
Travel $s$ is zero at contact. Backswing $b=10$\,cm and follow-through
$\ell=9$\,cm each have sixteen equal intervals, giving 33 distinct
stations $s_j$ including $s_0=0$.
For each nonzero station,
\begin{equation}
 \mathbf q_j=\underset{\mathbf q\in\mathcal Q_0}{\operatorname{argmin}}\,
 \mathcal L_{\rm IK}(\mathbf q,\mathbf p_B^\star(s_j),R_0,\mathbf q_0),
 \label{eq:reference-path-ik}
\end{equation}
Here $\mathcal Q_0$ uses native bounds and
$|q_i-q_{0,i}|\leq\delta_w$ for wrist joints $i=5,6,7$, with
$\delta_w=0.1$\,rad. These path-knot bounds exclude the contact margin $\mu$.
Solves proceed outward from contact, initialized at the solved neighbor.
Both IK stages require $\|\mathbf e_p\|\leq0.5$\,mm and
$\|\mathbf e_R\|\leq0.003$\,rad. A not-a-knot cubic spline
$Q_{\boldsymbol\xi}(s)$ interpolates the joint solutions.

\paragraph{Timing the stroke.}
The forward stroke starts at rest at $t=0,s=-b$, passes contact at speed
$v_c$, and stops at $s=\ell$. Within constant-jerk phase $m$, $u=t-t_m$ gives
\begin{equation}
\begin{aligned}
 s(t)&=s_m+v_mu+\tfrac12a_mu^2+\tfrac16j_mu^3,\\
 \dot s(t)&=v_m+a_mu+\tfrac12j_mu^2,\qquad
 \ddot s(t)=a_m+j_mu .
\end{aligned}
\label{eq:stroke-jerk-phase}
\end{equation}
Here $t_m,s_m,v_m,a_m$ are phase-start time, travel, speed, and acceleration,
and $j_m=\dddot s$ is jerk. Travel, speed, acceleration, and jerk use m,
m/s, m/s$^2$, and m/s$^3$. The joint spline gives
\begin{equation}
\begin{aligned}
 \mathbf q_{\rm ref}&=Q_{\boldsymbol\xi}(s),\\
 \dot{\mathbf q}_{\rm ref}&=Q'_{\boldsymbol\xi}(s)\dot s,\\
 \ddot{\mathbf q}_{\rm ref}
 &=Q''_{\boldsymbol\xi}(s)\dot s^2+Q'_{\boldsymbol\xi}(s)\ddot s,\\
 \dddot{\mathbf q}_{\rm ref}
 &=Q'''_{\boldsymbol\xi}(s)\dot s^3
   +3Q''_{\boldsymbol\xi}(s)\dot s\ddot s\\
 &\quad+Q'_{\boldsymbol\xi}(s)\dddot s .
\end{aligned}
\label{eq:stroke-timing}
\end{equation}
Terms are evaluated at $s(t)$, with primes differentiating travel and dots
time.

\paragraph{Sampling joint targets during deployment.}
The 33 spatial stations define a continuous joint path.
Knot IK and spline fitting finish before the forward stroke.
At each update, the timing curve determines the desired cue travel, and
the spline returns the corresponding seven joint angles:
\begin{equation}
\begin{aligned}
 \mathbf q_{{\rm ref},k}&=Q_{\boldsymbol\xi}(s(t_k)),\\
 \dot{\mathbf q}_{{\rm ref},k}
 &=r_k Q'_{\boldsymbol\xi}(s(t_k))\dot s(t_k).
\end{aligned}
\label{eq:stroke-runtime-sampling}
\end{equation}
Here $t_k$ is planned stroke-progress time at update $k$, and
$r_k\in[0,1]$ is the dimensionless progress rate. Deployment uses a nominal
10\,ms update period (100\,Hz). Under
nominal tick timing at unit rate, $t_k=k\Delta t$ with $\Delta t=0.01$\,s.
The progress controller can reduce the rate using joint-tracking feedback,
slowing trajectory-time advancement and the velocity target together.
Each update evaluates the precomputed spline without repeating the knot IK.
Reference-only execution sets the learned residual to zero. The native
posture controller processes these targets into validated commands for
the PD feedback and feed-forward control described in
Section~\ref{sec:arm-control-parameters}.

\paragraph{Feasibility and speed selection.}
Candidate profiles satisfy componentwise reference limits
\begin{equation}
\begin{aligned}
 \mathbf q_{\min}&\leq\mathbf q_{\rm ref}\leq\mathbf q_{\max},\\
 |\dot{\mathbf q}_{\rm ref}|&\leq\mathbf v_{\max},\quad
 |\ddot{\mathbf q}_{\rm ref}|\leq\mathbf a_{\max},\quad
 |\dddot{\mathbf q}_{\rm ref}|\leq\mathbf j_{\max}.
\end{aligned}
\label{eq:stroke-reference-limits}
\end{equation}
The bounds $\mathbf v_{\max},\mathbf a_{\max},\mathbf j_{\max}$ are
controller joint limits. Cartesian speed/acceleration/jerk limits also
apply. Derivatives are checked every 1\,ms and on both sides of jerk
transitions, with 1,001 spatial samples checking joint/wrist bounds.
Speed bisection at 0.001\,m/s resolution searches acceleration and braking
values $\{2,3,4,5,6,8,12\}$\,m/s$^2$ and jerk values
$\{40,60,80,100,120,160,240\}$\,m/s$^3$ for the fastest feasible sampled
profile. Slower requests scale time uniformly: speed fraction
$f\in[0.35,1]$ scales velocity, acceleration, and jerk by $f,f^2,f^3$.

At contact time $t_c$, the shoulder/elbow contribution must satisfy
\begin{equation}
 \mathbf d_0^\top J_{p,1:4}(\mathbf q_0)
 \dot{\mathbf q}_{{\rm ref},1:4}(t_c)\geq\rho_{\rm arm}v_c .
 \label{eq:stroke-propulsion}
\end{equation}
$J_{p,1:4}\in\mathbb R^{3\times4}$ contains the first four columns of the
cue-tip translational Jacobian, and $\rho_{\rm arm}=0.85$.
The planner checks torso-frame elbow displacement against designed
inspection, pre-strike, and backswing poses ($\tau_{\rm elbow}=3$\,cm),
plus clearance and posture constraints. The controller checks effort and
stopping limits before executing the reference with learned corrections.

%% file: sec/appendix_spin_control_20261114.tex
\subsection{Controlling the cue-ball contact point}
\label{sec:appendix-spin-control}
\begin{figure*}[t]
  \centering
  \includegraphics[width=\textwidth]{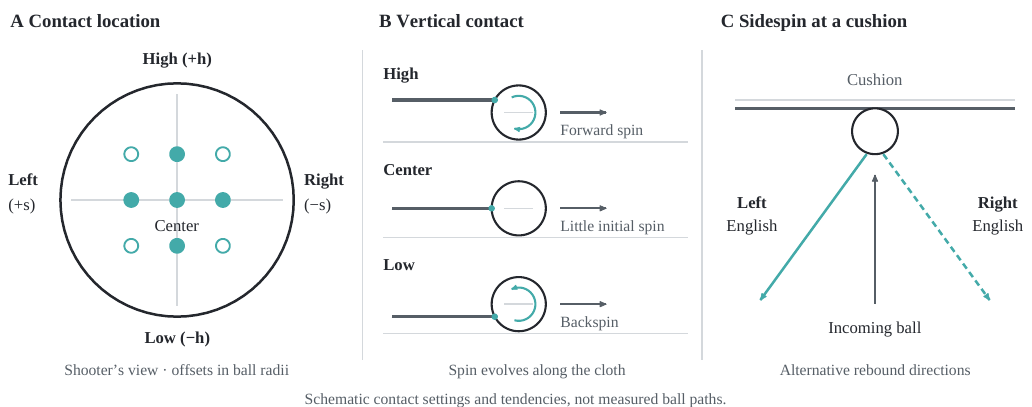}
  \caption{\textbf{Contact-point control for sidespin and vertical spin.}
  (A) Radius-normalized offsets, including combined settings (open markers).
  (B) Initial spin for rightward motion. (C) Sidespin changes cushion rebound.
  All panels are schematics.}
  \label{fig:spin-control}
\end{figure*}

\paragraph{Input and output.}
Shot direction, cue-ball center, speed, and normalized offsets $(s,h)$
define a contact pose and rebuilt reference. In the shooter's view
(Figure~\ref{fig:spin-control}), positive $s,h$ shift the cue line left and
up. Negative values select right English and low contact. Offsets vary
continuously, with $(0,0)$ giving center contact.

\paragraph{From offsets to a contact pose.}
For cue-ball center $\mathbf c_3$, radius $r$, horizontal heading
$\theta^\star$, and downward cue angle $\varepsilon$, the forward unit
direction is
\begin{equation}
 \mathbf d^\star=(\cos\varepsilon\cos\theta^\star,
 \cos\varepsilon\sin\theta^\star,-\sin\varepsilon)^\top.
\end{equation}
With $\mathbf e_z$ denoting vertical, define the shooter's left and
up directions as $\boldsymbol\ell=(\mathbf e_z\times\mathbf d^\star)/
\|\mathbf e_z\times\mathbf d^\star\|$ and $\mathbf v=\mathbf d^\star\times\boldsymbol\ell$.
The offset cue line first intersects the ball at
\begin{equation}
 \mathbf t_{\mathrm{spin}}=\mathbf c_3
 +r(s\boldsymbol\ell+h\mathbf v)
 -r\sqrt{1-s^2-h^2}\,\mathbf d^\star.
 \label{eq:spin-contact}
\end{equation}
The sphere intersection requires $s^2+h^2<1$. Planning further enforces
offset, joint, posture, clearance, and speed bounds. Setting $(s,h)=(0,0)$
recovers Eq.~\ref{eq:tip-contact-target}.

Arm motion shifts the cue within its trained range. Alternatively, paired
wrist-yaw adjustments shift it sideways while preserving heading, and wrist
pitch changes height and slightly changes elevation. The planner advances
the resulting cue axis to the sphere and rebuilds a straight stroke through
the contact point. Wrist verification, trajectory checks, and residual
control then use the same execution pipeline.

\paragraph{Contact setting versus ball outcome.}
High/low contact imparts forward/backspin. Travel, speed, and cloth friction
determine the spin remaining at collision and whether low contact yields
draw-back, a near stop, or continued forward motion~\cite{pr_alciatore2009drawbasics,pr_alciatore2009drawexamples}.
Left/right English changes cushion response and can also introduce cue-ball
deflection and spin-induced object-ball throw~\cite{pr_cross2008squirt,pr_alciatore2008poolphysics}.
Physical examples report encoder-based executed heights, distinct from
requested or bias-compensated settings. Optional vertical-bias compensation
lowers the planned contact by the calibrated rise during motion. The
low-contact example's 5.5\,cm post-collision travel comes from the head map.

%% file: sec/stroke_repro_20261114.tex
\begin{table*}[t]
\centering
\small
\setlength{\tabcolsep}{5pt}
\caption{Stroke-teacher objective and sampling parameters. Objective entries
are residuals before squaring. Every weighted residual has units of meters.
Objective positions use meters, angles radians, and velocities meters per second.
Angular and velocity multipliers have units m/rad and s, respectively.
J1--J7 denote the seven arm joints, ordered from shoulder to wrist.
$e_{\rm lat},e_{\rm vert}$ are lateral and vertical tip-position errors.
$\epsilon_{\rm yaw},\epsilon_{\rm pitch}$ are cue-axis yaw and pitch errors.
The tip-velocity components $v_{\rm fwd},v_{\rm lat},v_{\rm vert}$ are
along, across, and above the intended cue line. Here $v_{\rm request}$ is the
requested axial contact speed.
$d_{\rm vert}(e)=\operatorname{sgn}(e)\max(|e|-0.0005,0)$ applies a
0.5\,mm vertical deadband to vertical error $e$ in meters.
$g_{\min}$ is the minimum post-impact gap between cue tip and ball.
An unreached path station contributes zero. Rollout completion is checked
separately when retaining teachers.
Friction and gain multipliers are shared across joints. Bias and inertia
multipliers are sampled per joint.}
\label{tab:stroke-reproduction}
\begin{tabular}{@{}p{.20\textwidth}p{.35\textwidth}p{.39\textwidth}@{}}
\toprule
Component & Quantity & Weighted residual or sampling range \\
\midrule
Contact objective & Tip position and cue-axis orientation
 & $e_{\rm lat},\;0.6d_{\rm vert}(e_{\rm vert}),\;0.4\epsilon_{\rm yaw},\;0.05\epsilon_{\rm pitch}$ \\
 & Transverse velocity and axial speed error
 & $0.15v_{\rm lat},\;0.15v_{\rm vert},\;0.3(v_{\rm fwd}-v_{\rm request})$ \\
 & Clearance from the struck ball
 & $1.5\max(0,0.003-g_{\min})$ \\
Path objective & Stations $-8,-6,-4,-2$\,cm before contact
 & $0.7e_{\rm lat}(s),\;0.4d_{\rm vert}(e_{\rm vert}(s))$ at each station \\
 & Stations $+2,+4$\,cm after contact
 & $0.3e_{\rm lat}(s),\;0.2d_{\rm vert}(e_{\rm vert}(s))$ at each station \\
\midrule
Pose envelope & Lateral / forward / vertical offsets
 & $\pm30$ / $\pm30$ / $[-15,12]$\,mm \\
 & Yaw offset / downward elevation / lift
 & $[-8.6,13.8]^\circ$ / $[2.0,8.0]^\circ$ / $[0.30,0.43]$\,m \\
Training arm models & Identified arm / stiction variant & Probabilities $0.6/0.4$ \\
Dynamics & Friction / torque bias / rotor inertia / gains
 & Multipliers $[0.7,1.4]$ / $[0.7,1.3]$ / $[0.7,1.3]$ / $[0.95,1.05]$ \\
Timing & Loop latency / host delay / velocity delay
 & $[15,35]$ / $[9.2,11]$ / $[8,14]$\,ms \\
 & Feedback age / velocity-filter multiplier
 & $[6,10]$\,ms / $[0.8,1.2]$ \\
 & Additional joint delay / encoder-time jitter
 & J1/J4: $[0,2.5]$\,ms, others $[0,1]$\,ms / J4/J6 SD: $[0.2,1.2]$\,ms \\
Initial state & Joint offsets / longitudinal ball offset
 & $\pm(2,6,5,2,2,4,2)$\,mrad / $\pm5$\,mm \\
Impact & Restitution / impact-mass multiplier & $[0.7,0.9]$ / $[0.8,1.2]$ \\
\bottomrule
\end{tabular}
\end{table*}

\paragraph{Policy implementation.}
\label{sec:stroke-policy-details}
Stance planning uses the central 80\% of the pose ranges in
Table~\ref{tab:stroke-reproduction}, except that elevation and vertical
offset may use their full trained ranges. Wrist-corrected poses may also
use the full lateral/forward ranges. The policy state $\mathbf s_k$ at
control step $k$ contains twenty 30-value feedback samples (nominally
200\,ms): seven-joint angles, velocities, accepted-position errors, and
accepted velocities, plus encoder-sample age and interval. Its eleven geometric values are
phase in $[0,1]$, signed contact-plane distance (positive beyond contact),
and three-component tip-position, cue-axis unit-vector, and velocity
errors in the target cue frame. The 42 reference values comprise current
joint angles/velocities, future angles relative to the current reference,
and future velocities 50/100\,ms ahead.
Eight task values describe base-frame cue direction, requested speed,
lift, and nominal cue length, mass, and axial center of mass.
Seven previous applied joint corrections give
$20\!\times\!30+11+42+8+7=668$ inputs. Two 128-unit tanh layers feed a
linear seven-action output. Inputs exclude simulated ground truth and
randomized dynamics parameters.

\paragraph{Optimizing task-specific teachers.}
\label{sec:stroke-teacher-details}
A task fixes shooting pose, requested speed, reference, and sampled arm
dynamics. Each rollout executes that stroke under one correction schedule.
The offline teacher knows the dynamics and optimizes seven normalized
actions at six knots $t/t_c=\{0,.25,.5,.75,1,1.4\}$, where $t_c$ is contact
time from the end of backswing. Actions interpolate linearly and remain
constant after the last knot. Their stack $\mathbf A\in\mathbb R^{42}$
starts at zero within bounds $[-0.8,0.8]$.
Bounded Gauss--Newton steps with Broyden updates minimize
$J(\mathbf A)=\sum_m[w_m e_m(\mathbf A)]^2$ using
Table~\ref{tab:stroke-reproduction}'s errors $e_m$ and multipliers $w_m$.
Search allows twelve proposals after the initial rollout, with per-variable
step bound 0.25. Initial Jacobians average central-difference probes
$\pm0.15$ within four speed bands. Linearized steps add
$\|(0.0005\,\mathrm m)\mathbf A\|^2$ regularization.
Eligible teachers reach contact, settle without controller fault or second
strike, and achieve axial speed within $\pm5\%$ of the request. We retain
the eligible attempt with lowest objective. Search stops early when absolute
lateral/yaw/vertical errors are below 0.3\,mm/0.0005\,rad/1\,mm and lateral
error is below 0.5\,mm at every reached path station, in addition to eligibility.

\paragraph{Sampling and distilling.}
Poses mix uniform samples from the central 85\% of each range (65\%) and
recorded poses perturbed uniformly by 5\% of each envelope half-width (35\%).
Speed requests mix the controller-permitted maximum (35\%), a uniform
80--99\% of that maximum (35\%), and uniform 0.30--1.25\,m/s capped by
controller limits (30\%). Of 4,800 tasks, 4,391 yield teachers after 54,255
simulated rollouts. For each, zero-residual and selected-teacher states
are labeled with the selected schedule's time-matched actions.
We sample every forward-motion tick before the terminal zero-input interval,
excluding preparation, backswing, and settling. The resulting 219,366 pairs
split by task 80/20 into 3,513 training tasks (175,395 pairs) and
878 validation tasks (43,971 pairs). Both rollouts and all ticks of each
task stay together. Test seeds are independent.
Training-only input standardization precedes AdamW minimization of
Eq.~\ref{eq:stroke-supervised}, with learning rate $5\!\times\!10^{-4}$,
weight decay $10^{-3}$, batches approximately 256, 60 epochs, and a fixed random seed.
Validation loss selects weights. Controlled comparisons use one randomly
initialized student. Physical recordings use a student
initialized from an earlier distilled policy, sharing the teacher dataset,
architecture, observations, and filter. The training costs in
Section~\ref{sec:appendix-stroke-evaluation} apply to the controlled comparisons.

\paragraph{From seven actions to executable commands.}
\label{sec:stroke-action-filter}
Seven position-offset actions are clipped to $[-1,1]$, scaled by
$(.03,.03,.03,.03,.01,.01,.01)$\,rad, and filtered by an 80\,ms smoothstep
fade-in and three six-sample moving averages to give $\Delta\mathbf q_k$.
The velocity correction in Eq.~\ref{eq:residual-command} uses the configured
10\,ms filter interval:
\begin{equation}
 \Delta\dot{\mathbf q}_k
 =\frac{\Delta\mathbf q_k-\Delta\mathbf q_{k-1}}{\Delta t},
 \qquad \Delta t=0.01\,\mathrm{s}.
 \label{eq:residual-velocity-filter}
\end{equation}
A 180\,ms zero-input tail clears the filter before handoff. The controller
checks composed commands against motion limits. At deployment, encoder
feedback updates corrections at each step to track the reference, with
fixed weights, normalization, scales, and filtering. No teacher search runs
during the stroke.

\paragraph{Arm feedback gains and command limits.}
\label{sec:arm-control-parameters}
The native controller processes the corrected commands in
Eq.~\ref{eq:residual-command} into accepted joint-position and velocity
targets $q_i^{\rm tar},\dot q_i^{\rm tar}$ for joint $i$.
Its effort check uses
\begin{equation}
\begin{aligned}
 \hat\tau_i={}&K_{p,i}(q_i^{\rm tar}-q_i)
 +K_{d,i}(\dot q_i^{\rm tar}-\dot q_i)\\
 &+\tau_{{\rm ff},i},
\end{aligned}
\label{eq:arm-pd-effort}
\end{equation}
where $q_i,\dot q_i$ are encoder feedback, $K_{p,i},K_{d,i}$ are fixed
feedback gains, and $\tau_{{\rm ff},i}$ is feed-forward torque.
Table~\ref{tab:arm-control-parameters} lists the deployed gains and limits.
Speed and peak-effort caps use the native hardware ratings. Acceleration
and jerk caps are application settings for trajectory generation and
command validation, distinct from stopping-envelope bounds near joint limits.
Admission checks the total predicted effort $\hat\tau_i$ against the
peak-effort cap.

Feed-forward combines nominal-model gravity with reference-acceleration
compensation, including reflected rotor inertias of
$(0.141,0,0,0.0253,0,0.0243,0)$\,kg\,m$^2$ for J1--J7.
The dynamic term uses at most half the remaining peak-torque headroom
after PD feedback and gravity. The learned policy changes joint targets
through the filtered residual, while these gains remain fixed.
\input{tables/arm_control_parameters}

\paragraph{Physical policy timing.}
At a configured 10\,ms interval, the policy runs once per forward-stroke
update. Across 110 benchmark strokes, 5,081 forward-stroke evaluations take median
0.0156\,ms and p95 0.0230\,ms. SDK-accepted commands average 10.65\,ms apart
(approximately 94\,Hz).

%% file: tables/arm_control_parameters.tex
\begin{table}[t]
\centering
\small
\setlength{\tabcolsep}{4pt}
\caption{Arm PD gains and command limits. Each entry applies to every
joint in its group, ordered from shoulder to wrist. Both arms use these
settings.}
\label{tab:arm-control-parameters}
\begin{tabular}{@{}lrrr@{}}
\toprule
Parameter (unit) & J1--J2 & J3--J4 & J5--J7 \\
\midrule
$K_p$ (N\,m/rad) & 250 & 200 & 150 \\
$K_d$ (N\,m\,s/rad) & 10 & 5 & 2.5 \\
Speed (rad/s) & 6 & 6 & 12.56 \\
Acceleration (rad/s$^2$) & 94.665 & 85.095 & 136.962 \\
Jerk (rad/s$^3$) & 1415.462 & 2756.874 & 9293.698 \\
Peak effort (N\,m) & 52 & 28 & 6.8 \\
\bottomrule
\end{tabular}
\end{table}

%% file: sec/appendix_perception_evidence_20261115.tex
\section{Physical evaluation and perception}
\label{sec:appendix-physical-perception}
\label{sec:appendix-perception-evidence}
\input{sec/appendix_physical_protocols_20261120}
\subsection{Head-camera distance error}
\label{sec:study-r3}
Five touching balls provide known center separations of 57.15--228.60\,mm.
Three captures at each of four locations, 1.04--1.45\,m away, yield twelve
views with five detections each. One- through four-diameter separations
contribute 48/36/24/12 pairs, sharing balls and views.
\input{fig/r3_perception}

\paragraph{Results and analysis.}
Figure~\ref{fig:head-distance} shows estimated minus known separation.
We observe (i) mean errors of 2.42\,mm between neighbors and 9.18\,mm
across the row, and (ii) a $4.02\pm0.87\%$ first-to-fifth distance stretch
over twelve views (mean $\pm$ SD), motivating local wrist refinement.

\subsection{Wrist-camera repeatability}
\label{sec:wrist-repeatability}
At one fixed pre-strike pose, we compare individual frames with per-pixel
medians of ten RGB-D frames. Population SD measures stationary
repeatability rather than absolute accuracy.
\input{fig/wrist_repeatability}

\paragraph{Results and analysis.}
Figure~\ref{fig:wrist-repeatability} compares aggregation with single frames.
We observe (i) more than halved position SDs, including lateral SD from 0.87 to
0.34\,mm, and (ii) tip-height SD decreases from 0.09 to 0.03\,mm, supporting
median frame aggregation before correction.

\subsection{Identifying balls in the head view}
\label{sec:study-a4}
All-method accuracy uses 241 annotated balls from 21 head-camera scenes,
excluding eleven non-ball detections and one uncertain candidate.
Model-assisted manual annotations identify 19 cue balls. We compare the
stored live map, hue classifier, color prototypes, vision--language model
(VLM), and fusion. One VLM request contains each scene's ball crops.
Fusion accepts VLM confidence $\geq0.7$, otherwise using prototypes fitted
on two scenes. Additional subsets contain 212 balls after excluding those
two scenes and 159 clear balls without clipping or overlap.
\input{fig/results_ball_identity}

\paragraph{Results and analysis.}
Figure~\ref{fig:ball-identity} tests whether language-based recognition
and color prototypes provide complementary ball identities.
We observe that (i) fusion identifies 215/241 balls correctly (89.2\%),
compared with 75.5\% for prototypes and 71.0\% in the stored live map,
(ii) the VLM identifies 200/241 (83.0\%) when abstentions count as errors,
or 200/221 (90.5\%) among answered instances, and (iii) fusion recovers
15/19 cue balls versus 6/19 for the VLM, showing the benefit of the
prototype fallback. All methods have 100\% cue precision
on the annotated detections. Excluding fitting scenes gives 188/212 (88.7\%)
fused and 156/212 (73.6\%) prototype accuracy. Fusion identifies
150/159 clear balls (94.3\%).
The 21 VLM calls average 7.63\,s per scene (maximum 11.12\,s), costing
\$0.44 in total.

%% file: sec/appendix_physical_protocols_20261120.tex
\subsection{Physical execution timing}
\label{sec:appendix-runtime-coverage}
Table~\ref{tab:runtime-recovered} reports physical execution times.
Each stage uses all available timing samples from the retained benchmark shots.
Preparation includes corrections and retries.
Stroke timing includes settling but excludes
subsequent ball-rest observation, manual resets, and operator pauses.

\subsection{Physical aiming comparison by layout}
\label{sec:appendix-physical-aiming}
\paragraph{Potting outcomes.}
The five layouts are marked by daggers in Table~\ref{tab:r1-layout-outcomes},
all with 15\,cm object-to-jaw distance. Head-only aiming disables wrist
feedback but retains calibrated head perception and repeated stance
observations. It pots 0/5 at the left corner ($45^\circ$ cut, 45\,cm cue
travel), 5/5 and 4/5 at the middle pocket ($30^\circ$ and $45^\circ$ cuts,
45\,cm travel), and 3/5 and 4/5 at the right corner ($45^\circ$ cut,
20/45\,cm travel, respectively). Wrist-assisted results reuse the five
benchmark trials per layout, all 5/5. Table~\ref{tab:aiming-comparison}
reports the pooled comparison. Balls are reset manually between trials.

%% file: fig/r3_perception.tex
\begin{figure}[!htb]
\centering
\includegraphics[width=\columnwidth]{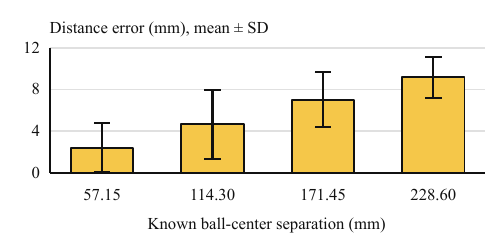}
\caption{\textbf{Head-camera distance error.}
Mean signed error $\pm$ SD over twelve views of five touching balls
(48/36/24/12 pairs). Positive values indicate overestimation.}
\label{fig:r3-perception}
\label{fig:head-distance}
\end{figure}

%% file: fig/wrist_repeatability.tex
\begin{figure}[!htb]
\centering
\includegraphics[width=\columnwidth]{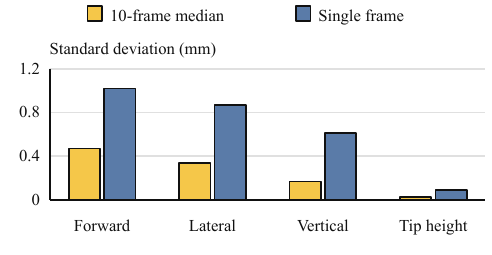}
\caption{\textbf{Wrist-camera repeatability.}
SDs from 200 individual frames and twenty ten-frame median RGB-D images.
Position offsets describe the cue-ball center relative to the cue tip.
Tip height is measured above the cloth.}
\label{fig:wrist-repeatability}
\end{figure}

%% file: fig/results_ball_identity.tex
\begin{figure}[t]
\centering
\includegraphics[width=\columnwidth]{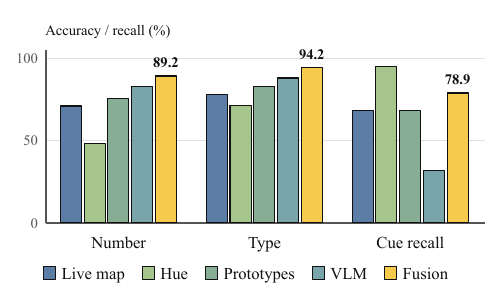}
\caption{\textbf{Ball identification from head images.}
Number/type accuracy: 241 balls, with VLM abstentions counted as errors.
Types: solid, stripe, cue, and eight ball.
Cue recall: 19 instances. Fusion uses confident VLM predictions
or falls back to color prototypes.}
\label{fig:ball-identity}
\end{figure}

%% file: sec/appendix_simulation_20261114.tex
\section{Simulation calibration and evaluation details}
\label{sec:appendix-simulation}
\subsection{How the simulated system is aligned with the robot}
\label{sec:appendix-sim-calibration}
Table~\ref{tab:sim-calibration} checks whether simulation reproduces the
robot's sensing and motion before controlled aiming and stroke comparisons.
Simulated drivers run deployed code with captured joint bounds,
inactive-arm posture, navigation limits, gentle transitions, feasibility/delay
checks, and pre-strike holding corrections. The controller receives rendered
images and joint feedback, while only the evaluator reads world truth.

\paragraph{Arm, base, and timing.}
We fit friction (Coulomb/breakaway and viscous), rotor inertia, drive gains,
bias loads, payload, and command/feedback delays to 35 physical
command--encoder recordings. Replay of 14 held-out sequences independently
tests nominal and identified models. Joint error compares simulation with
encoders. Shared forward kinematics gives tip error at each trace's
contact-plane crossing. Height and lateral errors use the target cue frame's
up and left axes.
Follow-through drop is the minimum base-vertical tip displacement from
contact-plane crossing through the remaining hit stage. Its RMS compares
simulated and encoder-derived drops. These metrics exclude cue flex.
The nominal model omits identified delays, testing timing and dynamics jointly.

Drive logs give translation at about 66\% of command during slow approach
and 96\% at cruise, plus slow-turning and breakaway responses.
Mean feedback period is 11.2\,ms, versus 10.6--11.3\,ms physically.

\paragraph{Sensor calibration and benchmark errors.}
Survey-map errors preserve the calibration's joint rail-tag covariance.
The benchmark, changed-physics, and harder-layout comparisons use depth scale
0.957, survey-derived lighting gains $(1,1.1,3.75)$,
exposure 1.6, and outline expansion of 1.3 ball radii (measured range
1.1--1.5). Initial physical wrist checks set per-axis position-noise SDs
of 4\,mm persistently per ball and 2\,mm per view. Stationary views retain their error.
Wrist rendering includes stereo depth noise. Head--wrist offset and
accumulated head-state calibration use the robot's observation procedure
without true ball positions. Physical outcomes and initial wrist readings
inform sensor fitting, so aggregate pot rates check calibration consistency.

Measured dimensions define table, pocket, and ball geometry. Ball dynamics
start at simulated cue contact, with cloth/collision priors varied in
changed-physics experiments. Color prototypes score 92.3\% on
1,103 held-out simulated balls and 75.5\% on 241 physical balls from different
image sets.

\paragraph{Additional changed-physics perturbations.}
One perturbed world per layout and three paired noise seeds give
105 attempts per method across 35 shared worlds. Cloth height and
corner/side pocket mouths vary by $\pm3$\,mm, cushion-nose height by
0--4\,mm, and cue-to-ball speed transfer by $0.92$--$1.08\times$.
Rolling friction varies log-uniformly by $0.6$--$1.6\times$. Uniform
coefficient ranges are 0.15--0.25 for sliding friction, 0.03--0.08 for
ball--ball friction, 0.92--0.98 for ball restitution, 0.60--0.85 for cushion
restitution, and 0.1--0.3 for cushion friction. Other scalar intervals are
also uniform.

Camera-to-cue offsets use independent per-axis Gaussian draws with SDs
0.85\,mm and $0.07^\circ$, clipped at two SDs. Before clipping, these imply
approximately 1.2\,mm SD per transverse tip coordinate at 0.72\,m from the
lens, matching rigid camera--cue calibration checks. Wrist depth noise has
SD $k_z z^2$, with depth $z$ in meters and $k_z\in[0.001,0.004]$\,m$^{-1}$.
Depth bias varies by $\pm0.5\%$. Planning retains nominal geometry and
camera calibration while only the simulated world changes.

\paragraph{Metrics and outcome tests.}
Cue-heading error compares cue azimuth at contact with the true ghost-ball
direction, including squirt compensation. Object-heading error compares
post-collision direction with ideal pocket entry. Lateral error compares
actual and requested tip offsets at cue--ball contact. All three use
simulator truth rather than encoder or wrist estimates. Contact summaries
include attempts that fail afterward. Head-only/coarse-to-fine counts are 95/95
for the benchmark, 95/87 with changed physics, and 25/26 for harder layouts.
Simulated pots exclude scratches. Physical labels count the called object
entering its pocket. Wilson intervals and two-sided Fisher tests pool
attempts without modeling pairing or repeated-layout dependence.

Fisher tests give $p=0.0228$, $0.144$, and $0.236$ for the benchmark,
changed-physics, and harder-layout all-attempt comparisons. Changed-physics
contact-conditioned outcomes are 75/87 with wrist assistance versus
64/95 head-only ($p=0.003$), excluding 18 and ten attempts without contact.
The main comparison retains all attempts, including feasibility refusals.

%% file: sec/appendix_prior_platforms_20261116.tex
\input{tables/prior_platforms_compact}

%% file: tables/prior_platforms_compact.tex
\begin{table*}[t]
\centering\small
\setlength{\tabcolsep}{5pt}
\renewcommand{\arraystretch}{1.12}
\caption{\textbf{Where \spoton{} differs from representative billiards robots.}
The comparison distinguishes pre-strike geometry correction from stroke
execution. \spoton{} couples head/wrist geometric refinement with learned
tracking correction of a pose-conditioned arm stroke. PR2 describes the cited released software.
Rail fiducials in our system register the table without tracking balls.}
\label{tab:prior-platforms}
\begin{tabularx}{\textwidth}{@{}p{0.14\textwidth} X X X@{}}
\toprule
Platform & Ball sensing & Pre-strike correction & Cue actuation and control \\
\midrule
Bristol~\cite{survey_ho2007_snooker}\newline Gantry
& Overhead camera, later robot-mounted camera
& Global and close-view positioning
& Pneumatic cue actuator \\
\addlinespace
Deep Green~\cite{pr_greenspan2008deepgreen}\newline Gantry
& Overhead camera and eye-in-hand camera
& Ball-center line aligned to overhead-view reference
& Linear electromagnetic actuator and pneumatic break cue \\
\addlinespace
PR2~\cite{survey_middle_berger2013billiardscode}\newline Mobile, two arms
& Onboard ball camera. Head stereo registers the table
& Re-observation and replanning after base motion
& Mechanical bridge with programmed wrist-joint stroke \\
\addlinespace
TUM~\cite{pr_nierhoff2011dual}\newline Mobile, two arms
& Ceiling camera for balls and cue
& Fine positioning after initial cue placement
& Gimbal cue holders with optimized arm posture and model-based stroke \\
\addlinespace
\textbf{\spoton{} (ours)}\newline Mobile, lift, cue arm
& \textbf{Onboard head and wrist RGB-D cameras}
& \textbf{Head ball bearing + wrist separation/bearing update ghost-ball aim}
& \textbf{Single-arm cue-line reference + learned tracking correction} \\
\bottomrule
\end{tabularx}
\end{table*}

%% file: sec/appendix_stroke_protocol_20261120.tex
\subsection{Evaluation protocol and training baselines}
\label{sec:appendix-stroke-evaluation}
Controller and training-method comparisons share 100 held-out task seeds,
crossed with loop latencies 20/25/35\,ms and
friction scales 0.8/1.0/1.2. Seeds are excluded from training and validation,
and the evaluation arm model from policy training. Methods share each task's reference and
sampled arm parameters. The primary request is 0.85\,m/s. The speed sweep
uses 0.40/0.65/0.85/1.05\,m/s on the same seeds and grid, capped by each
reference's admitted maximum. Distilled weights remain fixed across these comparisons.
At each speed, \StrokeRefusedTasks{} common reference-generation refusals
leave \StrokeAcceptedTasks{} tasks and \StrokeAttempts{} attempted executions
per method. Each attempt is one task--actuator pair, including all failures
after reference generation.

Other dynamics, delays, initial joint offsets, and ball placement follow
Table~\ref{tab:stroke-reproduction}, with identical draws across methods.
Configured host delay is 10.3\,ms. At 20\,ms loop latency, the simulator
shortens host delay to meet that total, yielding approximately 10.2\,ms
control intervals. The 25/35\,ms conditions yield approximately 11.1\,ms.
These intervals use simulation time, independent of worker load.

\paragraph{Contact and execution statistics.}
At the first forward crossing of the planned contact plane, launch error is
cue yaw plus modeled squirt relative to the planned launch direction.
Lateral/vertical errors are tip displacements from the contact target along
the target cue frame's lateral/up axes. Absolute-error p95, median
achieved/requested axial speed, and speed compliance within $\pm5\%$ use
all recorded contacts, including those followed by controller or settling
failure. Table~\ref{tab:stroke-deployment-detail} gives controller contact counts.
Healthy rates use all attempts. A healthy stroke reaches contact,
settles without controller fault or second strike, and meets the speed tolerance.

\paragraph{PPO.}
PPO shares distillation's reference generator, architecture, and task
distribution. Each iteration samples 192 tasks with four rollouts each and
Gaussian action noise of standard deviation 0.1. Advantages subtract the
mean of the other three returns for the same task and dynamics, then are
normalized.
The clipped surrogate uses range 0.2, learning rate $3\!\times\!10^{-4}$,
four update epochs, and early stopping at approximate KL divergence 0.02.
Reward is the negative teacher-objective norm in millimeter-equivalent
units, with fault cost 50 and an additional cost 10 for settling failure or
second strike. Total loss is capped at 50. Normalization uses 64 reference-only rollouts. Every four
iterations, 128 fixed validation tasks select the best weights within each
reported training budget.

\paragraph{Standalone DAgger.}
Starting from 1,200 requested teacher tasks (13,582 simulated strokes),
three rounds collect student rollouts on 1,100/1,100/1,000 fresh tasks.
The numerical teacher optimizes an additive correction to the student's
actions. Student-state labels are the sum of student action and selected
correction, clipped to $[-1,1]$. When a corrected rollout is selected, its
states and applied actions also enter the accumulated dataset.
Each round trains a fresh student using the same random seed and
joint-action mean-squared loss for 60 epochs. The rounds retain 985/996/885 tasks and cost
13,267/13,325/11,849 simulated strokes, including teacher search.
The final round is fixed before testing.

\paragraph{Training costs and additional results.}
Training costs count simulated stroke rollouts, including teacher search,
rather than tasks or control ticks. Training from scratch costs
52,224 or 159,744 rollouts for PPO, 52,023 for standalone DAgger,
and 54,255 for distillation. Table~\ref{tab:stroke-training} reports PPO
at the larger budget. At 52,224 rollouts, PPO achieves launch/lateral/vertical
p95 of $\StrokeValue{ppo52}{launch}^\circ$/\StrokeValue{ppo52}{lateral}\,mm/\StrokeValue{ppo52}{vertical}\,mm
and \StrokeValue{ppo52}{speed}\% speed compliance on the same 0.85\,m/s test.
Reference only, PPO at either budget, and distillation each record
\StrokeValue{reference}{contacts} contacts, while DAgger records
\StrokeValue{dagger_r3}{contacts}, out of \StrokeAttempts{} attempts per method.

\paragraph{Paired uncertainty.}
We recompute contact-error quantiles in 5,000 paired bootstrap resamples.
Each draws 100 task IDs with replacement, retaining all
nine actuator settings and matching draws across methods. Conditional on
the trained weights, the final DAgger round's launch-p95 difference from
distillation is
$0.015^\circ$ (95\% CI $[-0.013,0.046]^\circ$) and its lateral-p95
difference is $0.315$\,mm ($[-0.092,0.621]$\,mm).

%% file: sec/appendix_stroke_evidence_20261115.tex
\subsection{Controller comparisons and additional studies}
\label{sec:appendix-stroke-evidence}
\paragraph{Numerical baselines.}
Per-shot optimization uses the teacher's six-knot action schedule and
bounded least-squares search with Broyden updates~\cite{math_broyden1965},
requiring at most 13 rollouts (Appendix~\ref{sec:stroke-teacher-details}).
It optimizes once per task at nominal 25\,ms latency, unit dynamics
multipliers, midpoint delays/restitution, and zero initial joint offsets,
sample jitter, and ball displacement. The objective in
Table~\ref{tab:stroke-reproduction} penalizes cue yaw, whereas reported
launch error also includes modeled squirt.
The lowest-objective eligible schedule, including the initial zero
schedule, is reused across all nine test conditions without feedback
updates. If none qualifies, zero correction is executed and counted.
The known-dynamics optimizer instead searches with each condition's
complete parameters and initial offsets, reporting the initial zero
rollout as unhealthy if no candidate qualifies. All methods retain the
arm controller and the same correction limits and filter.

\paragraph{Tip-error feedback.}
This baseline uses measured joints and nominal forward kinematics.
Let $\mathbf p,R$ and $\mathbf p_r,R_r$ be measured and reference tip
poses in the base frame, with cue direction $\mathbf d=R_r(0,0,1)^\top$.
The projection $P=I-\mathbf d\mathbf d^\top$ removes axial translation
and cue-axis rotation from the errors:
\begin{equation}
 \mathbf e_p=P(\mathbf p-\mathbf p_r),\qquad
 \mathbf e_R=P R_r\operatorname{Log}(R_r^\top R)^\vee .
 \label{eq:stroke-feedback-errors}
\end{equation}
For translational/angular Jacobians $J_p,J_\omega\in\mathbb R^{3\times7}$,
set $J_w=[J_p^\top,\gamma J_\omega^\top]^\top$ and
$\mathbf e_w=[\mathbf e_p^\top,\gamma\mathbf e_R^\top]^\top$, with
$\gamma=0.5\,\mathrm{m/rad}$. Damped least
squares~\cite{ctrl_wampler1986dls} and accumulation give
\begin{equation}
\begin{aligned}
 \delta\mathbf q_n&=-J_w^\top(J_wJ_w^\top+\varepsilon I_6)^{-1}\mathbf e_w,\\
 \mathbf z_n&=\operatorname{clip}_{[-\mathbf c,\mathbf c]}
 (\mathbf z_{n-1}+k\,\delta\mathbf q_n),
\end{aligned}
\label{eq:stroke-feedback-update}
\end{equation}
Here $n$ indexes feedback updates, $\delta\mathbf q_n$ is the joint increment,
and $\mathbf z_n$ the accumulated correction, both in radians.
The identity matrices are $I\in\mathbb R^{3\times3}$ and
$I_6\in\mathbb R^{6\times6}$, $\varepsilon=10^{-5}\,(\mathrm{m/rad})^2$,
and $\mathbf z_0=\mathbf0$. The positive vector $\mathbf c$ contains the
joint scales in Appendix~\ref{sec:stroke-action-filter}.
Componentwise division $\mathbf z_n/\mathbf c$ supplies the common action
filter. Stroke timing follows the reference. We test dimensionless gains
$k\in\{0.03,0.06,0.10,0.20\}$, with $k=0.10$ in the compact table.

\StrokeDeploymentDetailTable
\paragraph{Computation and results.}
\spoton{} recomputes joint corrections from encoder feedback throughout
the forward stroke, \textbf{updating joint targets online every control step}
(nominally 10\,ms) \textbf{without exact actuator parameters}.
Median inference is \textbf{0.016\,ms/update} on the robot.
Per-shot optimization fixes its correction schedule before execution.
Separately timed, 187 nominal searches at 0.65/0.85\,m/s take median
\textbf{24.3\,s/shot} (p95 41.9\,s) on the simulation server, with sequential searches
parallelized across tasks. Table~\ref{tab:stroke-deployment-detail} shows
that (i) \spoton{} improves vertical p95 and speed compliance over nominal
optimization at both speeds, raising healthy execution from 65--67\% to
86--89\%, (ii) nominal optimization yields smaller launch/lateral p95,
and (iii) known-dynamics optimization provides an ideal-information oracle
reference, achieving the lowest contact errors among these three methods.
It uses exact test-condition dynamics to show the precision attainable
within the same correction limits when actuator-model uncertainty is removed.

\input{fig/results_teacher_size_replay}
\paragraph{Teacher-data size.}
Figure~\ref{fig:teacher-size-replay} tests how teacher-data size affects
accuracy on the shared 0.85\,m/s test, using 600--7,200 requested tasks.
Hollow markers show a second initialization at 4,800 tasks. We observe that
(i) increasing requests from 600 to 4,800 reduces launch/lateral p95 from
$\StrokeValue{d600}{launch}^\circ$/\StrokeValue{d600}{lateral}\,mm to
$\StrokeValue{scratch}{launch}^\circ$/\StrokeValue{scratch}{lateral}\,mm,
and (ii) the 4,800-task student gives the lowest observed launch/lateral
p95 among the tested task counts.

%% file: fig/results_teacher_size_replay.tex
\begin{figure}[!htbp]
\centering
\includegraphics[width=\columnwidth]{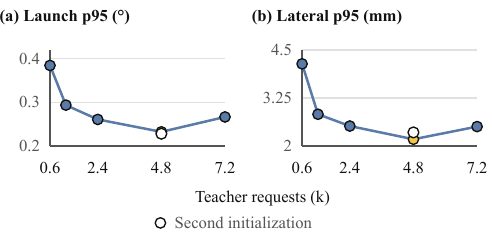}
\caption{\textbf{Teacher-data scaling.}
From-scratch policies with 0.6k, 1.2k, 2.4k, 4.8k, or 7.2k teacher requests
on the shared 0.85\,m/s test. Hollow markers show a second initialization
at 4.8k requests. Both panels report contact-error p95 over the same
task--actuator pairs as Table~\ref{tab:stroke-training}.}
\label{fig:teacher-size-replay}
\end{figure}

%% file: sec/appendix_agent_20261114.tex
\section{Agent evaluation details}
\label{sec:appendix-agent}
\paragraph{Tasks and protocol.}
Table~\ref{tab:agent-real-stack} evaluates whether a task agent can use
the robot's skills to execute three instructions: clear four balls in any
order, clear four balls in a specified order, and pot two specified targets
on the first and second shots. The first two tasks allow twelve shots.
The agent and task-specific scripts each receive the same five initial
layouts per task, giving fifteen episodes per controller. Each episode
also has a budget of 100 controller turns and 4,500 seconds of play.

\paragraph{Shared sensing and execution.}
Both controllers use the same simulated camera model, robot skills,
and feasibility checks, with up to two new table observations per shot.
The images reproduce measured head-camera ball colors. The agent receives
the corresponding fixed color descriptions in its observations and visual
identity checks, while scripts use the calibrated color classifier.
These descriptions contain no scene-specific ball identities. Only the
referee accesses simulator ground truth. It restores scratched cue balls,
objects potted on scratches, and objects potted out of order before the
next observation.

\enlargethispage{\baselineskip}
\paragraph{Metrics.}
A \emph{completed workflow} means that an episode contains at least one
complete sequence: localize the cue and target balls, accept a pot or safety
plan, successfully aim from the planned stance, and confirm a stroke from
sensor feedback.
This measures execution of the skill sequence. \emph{Task success} instead
requires completing the entire instruction. \emph{Credited pots} count only
object balls potted without a scratch or order violation.